\documentclass[10pt,twocolumn,letterpaper]{article}
\usepackage[utf8]{inputenc}
\usepackage[T1]{fontenc}
\usepackage[pagenumbers]{cvpr}
\usepackage{times}
\usepackage{graphicx}
\usepackage{amsmath,amssymb}
\usepackage{booktabs,tabularx,array,multirow}
\usepackage{colortbl}
\definecolor{resultblue}{rgb}{0.935,0.965,0.985}
\usepackage{microtype}
\usepackage{placeins}
\usepackage{capt-of,multicol}
\definecolor{cvprblue}{rgb}{0.21,0.49,0.74}
\usepackage[breaklinks,colorlinks,allcolors=cvprblue]{hyperref}
\hypersetup{pdftitle={RoboLesson: Closing the Learning Loop for Robot-Use Agents via Adaptive Curricula},pdfsubject={Feedback-driven curricula and measured experiments},pdfauthor={Rongkang Chen, Yuchen Kang, Ning Zhang, Yu Qiu, Chenhui Wang, Xiaoyu Yue, Lei Yi, Wenwei Zhang, Yixiao Ge}}
\def\confName{CVPR}
\def\confYear{2027}
\newcolumntype{Y}{>{\raggedright\arraybackslash}X}
\newcolumntype{L}{>{\raggedright\arraybackslash}X}
\newcolumntype{P}[1]{>{\raggedright\arraybackslash}p{#1}}
\newcommand{\system}{RoboLesson}
\newcommand{\topic}[1]{\noindent\textbf{#1}\enspace}
\newcommand{\smallhead}[1]{\paragraph{#1}}
\newcommand{\viewpair}[3]{\begin{minipage}[t]{.48\linewidth}\raggedright
{\bfseries #2}\par\vspace{3pt}
\begin{tabular}{@{}c@{\hspace{4pt}}c@{}}
\includegraphics[width=.46\linewidth]{supplementary/figures/#1.jpg}&
\includegraphics[width=.46\linewidth]{supplementary/figures/#1-final.jpg}\\[-2pt]
\footnotesize Initial view & \footnotesize Reference terminal view
\end{tabular}\par\vspace{-2pt}{\small #3}\end{minipage}}
\newcommand{\levelband}[1]{\par\medskip\hrule height .4pt\vspace{5pt}\noindent #1\par\vspace{5pt}\hrule height .4pt\smallskip}
\newcommand{\pairrow}[2]{\par\noindent #1\hfill #2\par\medskip}
\newcommand\blfootnote[1]{%
  \begingroup
  \renewcommand\thefootnote{}\footnote{#1}%
  \addtocounter{footnote}{-1}%
  \endgroup
}
\title{RoboLesson: Closing the Learning Loop\\
for Robot-Use Agents via Adaptive Curricula}
\author{
Rongkang Chen$^{1,2,*}$\quad
Yuchen Kang$^{1,*}$\quad
Ning Zhang$^{1,*}$\quad
Yu Qiu$^{1}$\quad
Chenhui Wang$^{1}$\\
Xiaoyu Yue$^{1}$\quad
Lei Yi$^{1,\dagger}$\quad
Wenwei Zhang$^{1}$\quad
Yixiao Ge$^{1}$\\[4pt]
$^{1}$XPENG Robotics \qquad $^{2}$Peking University
}
\date{}

\begin{document}
\maketitle
\blfootnote{$^{*}$Equal contribution.\quad $^{\dagger}$Corresponding author.}

\raggedbottom
\suppressfloats[t]

\begin{figure}[t]
    \centering
    \includegraphics[width=\linewidth]{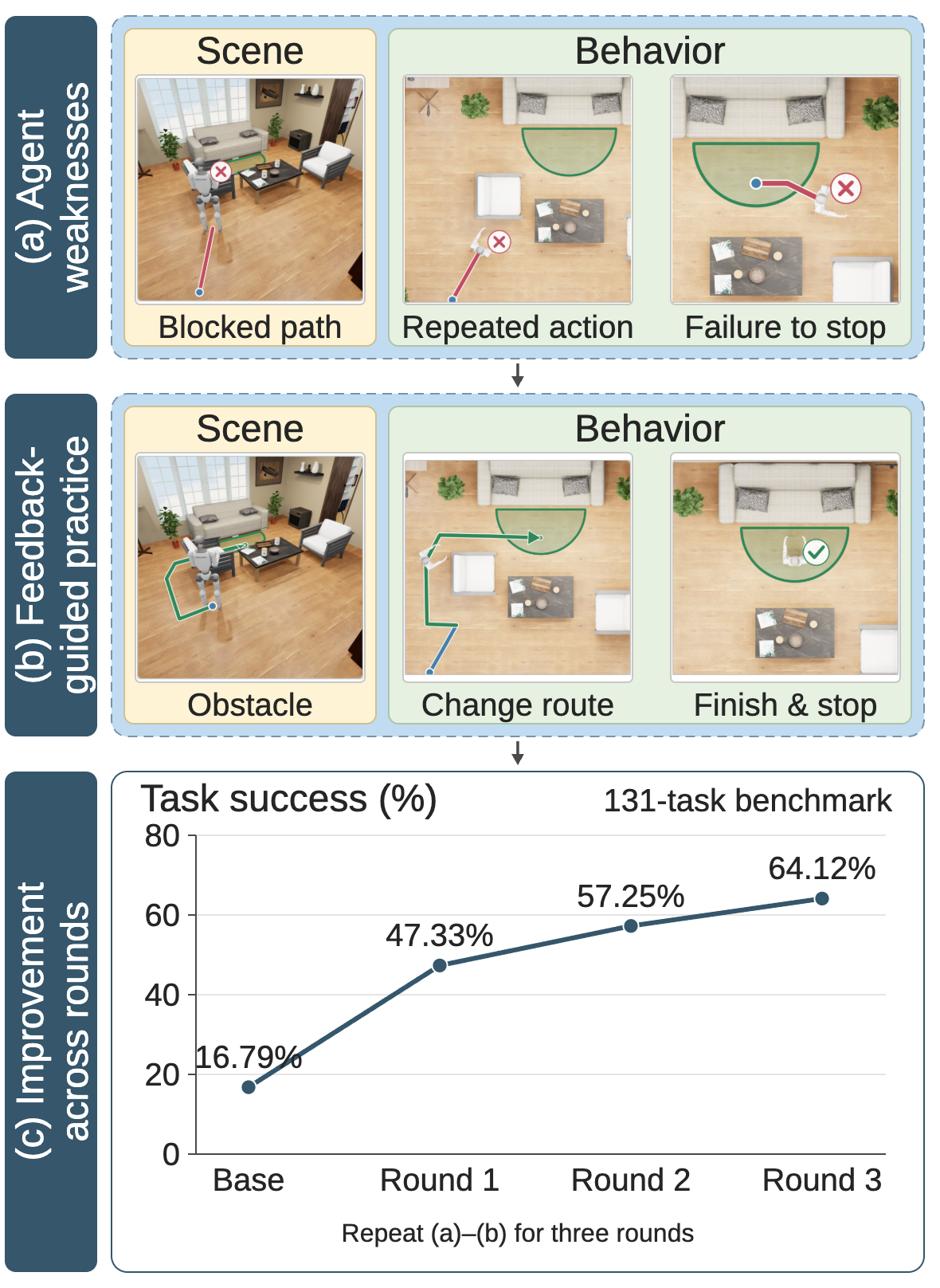}
    \caption{\textbf{\system{} adapts practice to the current agent.}
    (a) Illustrative scene and behavior feedback reveal environmental and decision-level weaknesses.
    (b) Its adaptive curriculum guides the allocation of scene and behavior practice, which \system{} turns into verified training experience.
    (c) Three learning rounds improve task success from 16.79\% to 64.12\% on the fixed 131-task benchmark.}
    \label{fig:teaser}
\end{figure}

\begin{abstract}
Improving the end-to-end task performance of robot-use agents requires scalable ways to learn from interactions. Simulation provides repeatable task execution and verifiable outcomes, so agents can expose weaknesses and learn from targeted experience. However, manual coordination across scene setup, data generation, training, and evaluation limits efficiency and scalability, while fixed training distributions fail to match evolving learning needs. We present \mbox{\textbf{\system{}}}, a closed-loop learning system that connects weakness diagnosis, on-demand practice supply, model updates, and independent re-evaluation in an automated pipeline. Within each round, its adaptive curriculum uses feedback from complete simulated executions to jointly select which scene conditions need more exposure and which student decisions require corrective supervision. Guided by this curriculum, \system{} retrieves, edits, and generates scenes on demand to expand the supply of executable tasks and reference-verified experience and update the model. It then re-evaluates progress on held-out tasks and runs the updated agent on separate learning tasks to drive the next round as weaknesses evolve. Experiments on our embodied task suite show that this joint adaptive curriculum consistently outperforms static curricula across 2B, 27B, and 35B Qwen models, while curriculum ablations confirm gains over scene-only and behavior-only variants. Gains from lower-level tasks transfer to higher-level tasks without direct supervision, and three rounds of learning improve Qwen3.6-35B's task success rate from 16.79\% to 64.12\% while maintaining strong general visual capabilities. Further improvements on external tasks and benchmarks support the generality of \system{}.
\end{abstract}

\section{Introduction}
\label{sec:intro}

Guided by Sutton's \emph{Bitter Lesson} that general learning methods scale with computation~\cite{sutton2019bitterlesson}, we aim to improve the end-to-end performance of robot-use agents (RUAs) by scaling learning from simulated interactions.
RUAs combine foundation models' visual, reasoning, and coding capabilities~\cite{zhang2026astra_robodojo,galbot2026astra_capabilities,dai2026astra_navigation,anthropic2026opus55,anthropic2026fable52,anthropic2026robotics} with specialized robot policies.
Repeatable simulation supports complete task executions with verifiable outcomes~\cite{savva2019habitat,li2023behavior1k}.
Yet turning executions into continual improvement spans scene and task construction, execution and trace collection, weakness diagnosis, verified data generation, training, and re-evaluation.
Manual diagnosis and coordination across these stages limit both pace and scale, calling for a closed-loop learning system that identifies current weaknesses from execution feedback and generates targeted training experience.

Sustaining this loop requires both continual task supply and an adaptive curriculum.
While embodied self-improvement can also revise skills~\cite{wang2024voyager,ding2026zetta} or adapt parameters directly~\cite{li2026sees}, we focus on generating experience matched to evolving weaknesses, since fixed distributions repeat mastered cases and miss new failures.
Prior methods address parts of this gap: WEDGE builds environments around policy weaknesses~\cite{zhang2026wedge}, DAgger queries experts on learner-reached states~\cite{ross2011dagger}, and EmbodiRSI pairs rollout-triggered error recovery with weak-configuration recollection in reconstructed tabletop workspaces for manipulation policies~\cite{lang2026embodirsi}.
For general-purpose RUAs, however, visual perception, multi-step tool use, recovery, and explicit completion are coupled across diverse layouts.
Shifting or rotating a target, for instance, can alter the approach path and expose new turning, correction, or stopping failures.
Existing methods do not combine cross-layout controlled scene comparisons with reference-verified screening of student decisions that impair completion: under a shared budget, which scene conditions need more practice, and which decisions within them require supervision?

We propose \textbf{\system{}}, an executable closed-loop learning system for improving end-to-end RUA performance across rounds.
In each round, \system{} provisions simulated scenes and tasks, runs the current agent through unified robot-execution and tool interfaces while logging observations and execution traces, and diagnoses weaknesses in visual decision-making, action coordination, and completion judgment.
Guided by its adaptive curriculum, the system retrieves, edits, or generates scenes on demand, produces reference-verified experience, and updates the visual decision model.
Independent evaluations measure end-to-end gains and capability retention, while executions of the updated agent on separate learning tasks supply feedback for the next round of scene supply and experience generation.

Within this loop, the adaptive curriculum jointly allocates the experience budget using two complementary comparisons.
On the scene axis, it pairs baseline scenes with controlled scene variants across independent layouts under identical initial states, task semantics, and budgets, assigning more practice to factors that consistently lower success while retaining baseline coverage.
On the behavior axis, it screens complete student trajectories using execution signals such as stalled progress or misjudged completion to flag candidate error steps.
For each flagged step, it restores the preceding state and history and compares reference continuations taken immediately before or after the student's action, verifying which decisions impair completion and warrant corrective supervision while preserving student history.

On our embodied task suite, this joint adaptive curriculum consistently outperforms static curricula across 2B, 27B, and 35B Qwen models, while single-round ablations under comparable supervision budgets confirm gains over scene-only and behavior-only variants.
Across 131 evaluation tasks, three closed-loop rounds raise Qwen3.6-35B's end-to-end success rate from 16.79\% to 64.12\% (Fig.~\ref{fig:teaser}), transfer gains from lower-level training to higher-level tasks without direct supervision, and preserve strong general visual capabilities.
Adapting the loop to external benchmarks (R2R-CE and VIGIL) also improves task performance.
Our contributions are:
\begin{itemize}
    \item \textbf{\system{}}, an executable closed-loop learning system integrating scene and task provisioning, simulated robot execution and tool interfaces, trace and signal collection, reference-verified experience production, model updates, and complete-task re-evaluation across rounds.
    \item \textbf{A joint scene and behavior adaptive curriculum}, which combines controlled scene-variant comparisons with trajectory screening and counterfactual reference continuations to allocate environmental practice and corrective supervision from execution feedback.
\end{itemize}

\section{Related Work}
\label{sec:related}

\subsection{Embodied Learning and Agents}

Embodied systems use both robot-specific policies and general-purpose foundation models. Robot-policy learning includes vision-language-action models~\cite{kim2024openvla,octo2024generalist,black2025pi0,pi2025pi05} and world-action models connecting action generation with future-observation modeling~\cite{lu2026wamsurvey,ye2026gigaworldpolicy,liu2026geact2}. uni-robot-agent standardizes tools and feedback~\cite{yuan2026unirobotagent}, OpenRUA exposes ROS~2 interfaces~\cite{chu2026openrua}, and PEAR trains robot-use reasoning models through simulation-based reinforcement learning with a staged curriculum~\cite{tang2026pear}.

Robot-policy data come from collection and synthesis: DROID records real-world teleoperated demonstrations~\cite{khazatsky2024droid}, Open X-Embodiment aggregates datasets across robots~\cite{openx2024embodiment}, and MimicGen adapts human demonstrations to new configurations~\cite{mandlekar2023mimicgen}. X2Real complements these resources with simulation-based evaluation of generalist robot policies~\cite{ruan2026x2real}. For continued RUA training, experience must also be organized into curricula matched to current model capabilities, selecting both the conditions to practice and the decisions to supervise. Existing synthesis methods address these two dimensions: scene conditions and learner-state supervision.

\subsection{Scene-Level Experience Synthesis}
\label{sec:rw_scene}

Curriculum learning and environment design adapt practice conditions. ALP-GMM selects environment parameters by absolute learning progress~\cite{portelas2020alpgmm}; PAIRED trains an environment generator using differences between protagonist and antagonist returns~\cite{dennis2020paired}; and Prioritized Level Replay schedules levels by learning potential~\cite{jiang2021plr}. OMNI-EPIC generates executable environments using an archive~\cite{faldor2025omniepic}. Related approaches use open-ended coevolution, regret-based design~\cite{wang2019poet,wang2020enhancedpoet,parkerholder2022accel}, or language-model-generated curricula~\cite{liang2025eurekaverse}. WEDGE diagnoses weaknesses from successful and failed rollouts, maps them to controllable scene factors, calibrates difficulty, and repeats diagnosis after adaptation~\cite{zhang2026wedge}. These methods guide where to collect experience.

\subsection{Learner-State Experience Synthesis}
\label{sec:rw_state}

DAgger queries experts on learner-reached states~\cite{ross2011dagger}. Subsequent methods gate queries by safety, uncertainty, or risk~\cite{zhang2017safedagger,menda2019ensembledagger,hoque2021lazydagger,hoque2022thriftydagger}, or incorporate human interventions~\cite{kelly2019hgdagger,mandlekar2020iwr,liu2023sirius}. RLIF and HIL-SERL connect interactive feedback to reinforcement learning~\cite{luo2024rlif,luo2025hilserl}, while $\pi^{*}_{0.6}$ learns from policy experience and expert corrections~\cite{pi2025pistar06}. For language agents, ETO contrasts successful and failed trajectories~\cite{song2024eto}, Agent-R revises failures for self-training~\cite{yuan2025agentr}, and Reflexion retains verbal feedback without parameter updates~\cite{shinn2023reflexion}. EmbodiRSI already links adaptive collection with corrective supervision, combining continuations from policy-reached states with collection targeting weak configurations~\cite{lang2026embodirsi}.

Self-improvement systems revise reusable skills, programs, and execution harnesses~\cite{wang2024voyager,stacxphysicalrsi,ding2026zetta,yu2026robodoctor,hu2026embodiedturing,sun2026reskill}. EmbodiedRSI guides exploration and code--skill evolution~\cite{song2026embodiedrsi}, while RoboACE co-evolves curriculum and execution harnesses around frozen models~\cite{zhao2026roboace}. Drawing on this iterative principle, our adaptive curriculum jointly allocates scene conditions, supervision targets, and experience sources under a shared production budget. Controlled scene comparisons and reference-verified trajectory feedback guide these allocations. For RUAs, supervision addresses recovery and completion decisions, with corrective continuations preserving the student's interaction history. \system{} connects verified experience production, model updates, and renewed diagnosis.

\section{Method}
\label{sec:method}

\system{} is a closed-loop learning system that connects scene and task supply, agent execution, verified experience production, and model updates. Within this loop, its adaptive curriculum uses execution feedback to allocate practice across task types, scene conditions, and behavioral decisions. Updated agents provide the feedback for subsequent rounds.

\begin{figure*}[t]
    \centering
    \includegraphics[width=\textwidth]{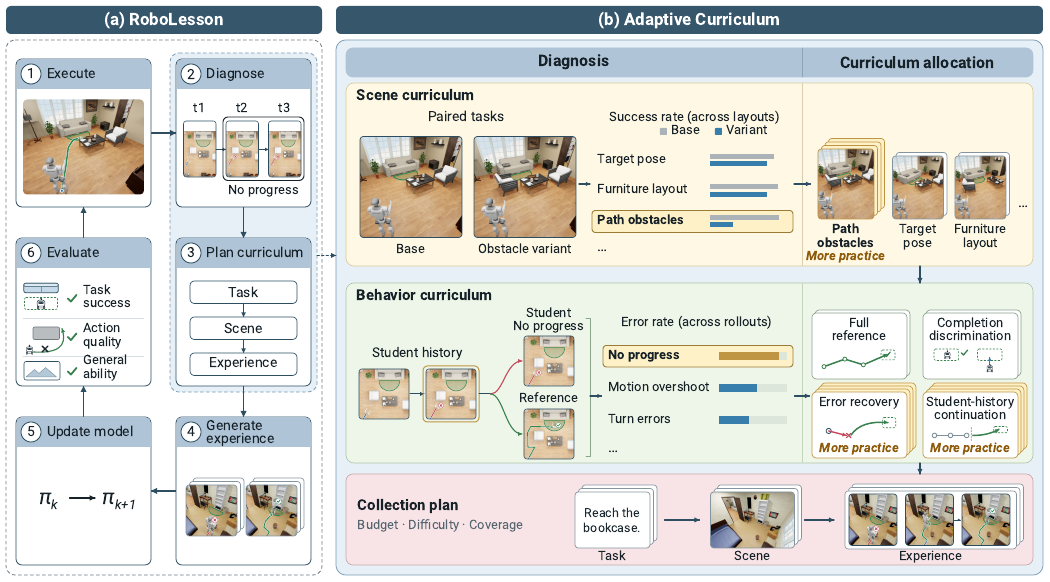}
    \caption{\textbf{\system{} and its feedback-driven curriculum mechanism.} (a) Six stages connect task execution, learning-need diagnosis, joint curriculum construction, verified production, model updates, and evaluation. (b) Development feedback guides learning-side diagnosis and task-type allocation. Scene comparisons determine where to practice; verified behavior feedback determines which states and decisions to supervise within those scenes. Both allocations form a joint collection plan under shared budget, difficulty, and coverage constraints. The scene success rates and behavior error rates are illustrative.}
    \label{fig:overview}
\end{figure*}

\subsection{The RoboLesson system}
\label{sec:loop}

\textbf{Executable tasks and learning objective.} We train RUAs to interpret visual observations and instructions, coordinate actions or skills, track progress, and recognize completion. Each task specifies a scene, instruction, initial state, targets, action interface, and execution budget, with success conditions defined by the task family's goals and evaluation protocol. Student evaluation, demonstration acceptance, and environment-side rewards use this same task definition.

Tasks in a family share execution semantics and an adaptation interface; task types specify different goals within that family. Capability requirements, verified reference length, and subgoal structure define difficulty under each family's action interface. Section~\ref{sec:protocol} presents our custom task hierarchy; external task families retain their own task definitions and evaluation protocols.

\textbf{Execution, supply, and adaptation.} A shared tool interface supports observation, motion, navigation, posture, manipulation, and communication. Task adapters map model actions or tool calls to simulator operations or skill execution and return model-visible observations and action results. An independent evaluator assesses task progress and completion, while the system records states and interaction histories for diagnosis and replay.

AVeG~\cite{chen2026aveg} supplies verifiable, task-aware scenes and task-preserving variants. \system{} uses this generation capability to build feedback-driven scene and behavior curricula for iterative agent improvement. Task generators bind instructions, targets, and initial states for diagnosis and curriculum production. Task-family adapters specify success evaluation, reference supervision, and experience generation. Model interfaces handle policy inputs and outputs, while trainer interfaces pass accepted experience or policy rollouts to the learning backend. These interfaces allow the loop to support task families with different execution and supervision requirements.

A reference program is a task-specific controller, planner, or skill script that uses environment state to generate actions or continuations. It can execute from a task's initial state or a restored student state, producing trajectories that serve as supervision after task verification.

\textbf{Six-stage improvement loop.} The system connects these capabilities through six stages (Fig.~\ref{fig:overview}):

\textbf{(1) Task execution and feedback.} The current agent attempts complete tasks, producing outcome scores and observation-action histories. Scores summarize capabilities, while histories expose the decisions leading to each outcome.

\textbf{(2) Learning-need diagnosis.} Guided by evaluation gaps, the system constructs reference-verified learning tasks and analyzes student execution to identify weak task groups, scene conditions, and decision stages. Controlled scene comparisons and reference continuations provide evidence for these needs.

\textbf{(3) Joint curriculum construction.} The adaptive curriculum converts these needs into a budgeted plan over task types, difficulty, scene conditions, and behavioral experience. The plan combines focused practice with minimum coverage and diversity requirements under the round's total budget.

\textbf{(4) Scene, task, and experience production.} AVeG and task generators create the planned task instances. Collectors execute them to obtain demonstrations and continuations for supervised fine-tuning, with verification and export alongside their observations and histories. Reinforcement learning collects policy rollouts with environment-side rewards.

\textbf{(5) Model update and deployment.} The system trains on collected experience, assesses task performance and general visual capabilities, and selects checkpoints for deployment, with model merging when needed.

\textbf{(6) Evaluation and feedback return.} Fixed evaluation tasks measure task improvement and capability retention; the deployed model and its feedback enter the next round.

For the student \(\pi_k\) at round \(k\), let \(F_k^{\mathrm{dev}}\) and \(F_k^{\mathrm{learn}}\) denote feedback from development evaluation and learning-side execution, respectively, and \(\Omega_k\) the task-family constraints. One iteration is

\begin{equation}
\begin{aligned}
q_k &= \operatorname{Curriculum}(F_k^{\mathrm{dev}},F_k^{\mathrm{learn}};\Omega_k), \\
\mathcal{D}_k &= \operatorname{CollectVerify}(q_k,\pi_k), \\
\pi_{k+1} &= \operatorname{Update}(\pi_k;\mathcal{D}_k,\mathcal{R}_k).
\end{aligned}
\label{eq:robolesson-round}
\end{equation}

Here, \(q_k\) is the curriculum, \(\mathcal{D}_k\) the accepted experience, and \(\mathcal{R}_k\) the replay or auxiliary data. Update includes training and any merging used before deployment; \(\pi_{k+1}\) is the deployed model that enters the next round.

\subsection{Adaptive curriculum: joint construction}
\label{sec:robolesson-curriculum}

The adaptive curriculum combines feedback-based learning-need diagnosis with joint allocation across task types, scene conditions, and behavioral experience. Development evaluation identifies task types that need improvement. The system then constructs reference-verified learning tasks and runs the current student, using scene comparisons and trajectory analysis to locate the environmental conditions and decision stages that need practice.

\textbf{Joint allocation.} The adaptive curriculum first allocates task types and difficulty, then assigns scene conditions and behavioral experience within them. Each enabled type receives minimum coverage; additional budget follows diagnosed weaknesses and capability-retention needs. Within a task family, the curriculum over task type \(g\), scene condition \(f\), and experience category \(z\) is

\begin{equation}
q_k(g,f,z)=q_k(g)\,q_k(f\mid g)\,q_k(z\mid g,f).
\label{eq:robolesson-allocation}
\end{equation}

The scene curriculum uses comparison results to decide which environmental conditions need more practice, while the behavior curriculum selects decisions to supervise within those tasks. For example, when a target-pose variation exposes coordination and completion errors, the same scene allocation can supply both complete demonstrations and experience targeting those stages.

A task-family configuration specifies coverage, allocation rules, experience recipes, and diversity constraints. An AI planner uses feedback to choose difficulty priorities and adjust the strategy when supply is insufficient; the program turns these choices into quotas and executes production. The configuration can be reused in later rounds and across deployments, with curriculum priorities updated from model feedback.

\subsection{Scene curriculum}
\label{sec:scene}

\textbf{Controlled diagnosis.} The scene curriculum compares baseline scenes with controlled variants to identify factors affecting task success, including target pose, asset replacement, scene appearance, furniture layout, and path obstacles. The system first calibrates difficulty to select conditions under which the current model exhibits both successes and failures, then constructs reference-verified task pairs across independent layouts. Each pair uses the same student, initial state, task semantics, action interface, and execution budget.

The system aggregates paired differences in complete-task success across initial-condition groups and independent layouts, using the changes in success and their consistency across layouts to set curriculum priorities.

\textbf{Feedback-directed scene supply.} The curriculum assigns more budget to selected factors while retaining coverage of baseline scenes and other variants. These factors specify the types and parameters of further scene edits, which AVeG~\cite{chen2026aveg} produces by retrieving and editing reusable scenes or, when supply is insufficient, generating new scenes that pass physical checks, visual qualification, and reference execution. The curriculum can emphasize several factors; when no clear priority emerges, the budget follows the coverage requirements.

\FloatBarrier
\subsection{Behavior curriculum}
\label{sec:behavior}

\textbf{Locating learning needs.} Within the scenes selected by the scene curriculum, the system examines state changes and execution events across complete student trajectories. It uses these signals to locate decisions that may need supervision, for example when execution stalls or the agent misjudges completion.

For each selected decision, the system restores the preceding state and history and compares two reference continuations: one takes the reference program's next action, while the other keeps the student's action before handing control to the reference. Their outcomes on the same task under comparable budgets reveal the decision's effect and whether its consequences are recoverable: pre-action success paired with post-action failure indicates that retaining the step prevents completion and prioritizes it for supervision, whereas dual successes indicate a recoverable deviation and dual failures do not isolate that step.

\textbf{Four experience categories.} Our custom task framework uses this feedback to construct four complementary categories of experience. Other task families can add categories and recipes through their adapters.

\textbf{Full reference trajectories} demonstrate successful execution from the initial state. \textbf{Completion discrimination} provides contrasting states that require either immediate completion or further action. For \textbf{Error recovery}, the system introduces perturbations corresponding to diagnosed problems into verified trajectories. The reference program then generates recovery experience. \textbf{Student-history continuation} targets erroneous decisions in actual student execution and generates reference continuations while preserving the student's observations and action history. Takeover points cover different task stages.

The behavior curriculum uses the diagnosis to allocate more experience to weak stages and error types while retaining coverage of each experience source.

\begin{table*}[t]
\caption{Task levels evaluated in this study. Shared completion and safety requirements are specified in Sec.~\ref{sec:task-protocol}.}
\label{tab:levels}
\centering
\small
\setlength{\tabcolsep}{4pt}
\renewcommand{\arraystretch}{1.12}
\begin{tabularx}{\textwidth}{P{0.045\textwidth}YYY}
\toprule
Level & Required capability & Example tasks & Task-specific success requirements \\
\midrule
L1 & Execute one atomic action with an explicit direction or magnitude. & Move a specified distance; rotate by a specified angle; stop. & Displacement or rotation within tolerance; physical stopping when requested. \\
L2 & Observe, act, and correct around a visual target. & Face an object; adjust distance; approach its front region. & Joint satisfaction of the required position, distance, and orientation. \\
L3 & Reach a visual goal while avoiding local obstructions. & Navigate directly or detour around furniture. & Reach the valid region along a collision-free route. \\
L4 & Use active observation and cross-view memory, or prepare and execute a skill handoff. & Look around and count; navigate then inspect; approach and interact; align for manipulation or sitting. & Required observation coverage and answer, or correct target and handoff readiness, with a downstream outcome for full handoff tasks. \\
\bottomrule
\end{tabularx}
\end{table*}

\subsection{Verified production and model update}
\label{sec:system}

Verified full trajectories and continuation or phase segments form training episodes, which are split into action-level training samples containing model-visible observations and histories. Training targets come from accepted reference outputs; the student's incorrect actions remain in the history for learning subsequent recovery. Each training episode yields one or more such samples covering execution or completion decisions.

The system checks experience counts and cross-coverage across layouts, targets, asset categories, task types, and behavioral stages against the curriculum plan. Sampling, target selection, or AVeG supply fills remaining gaps.

Supervised fine-tuning updates the model using accepted experience and replay or auxiliary data; reinforcement learning optimizes the policy using environment rewards from collected rollouts.

After training, the system assesses task performance and general visual capabilities to decide whether to merge and which checkpoint to deploy. When used, TIES~\cite{yadav2023ties} combines the trained checkpoint, the round's starting checkpoint, and the original base model; the latter two coincide in round one. The deployed model is evaluated under fixed task conditions and returns to learning-side execution to provide feedback for the next curriculum.

\section{Evaluation Tasks and Protocol}
\label{sec:protocol}

\subsection{Task hierarchy and construction}

Our task suite groups tasks by the capabilities they require, allowing us to assess basic-skill learning and transfer to more demanding tasks. Capability requirements increase across levels: higher-level tasks build on lower-level skills and require their coordination to meet more complex goals. Table~\ref{tab:levels} covers the levels evaluated here, with L3 extending L2 to visual local obstacle avoidance. The full hierarchy also defines ordered multi-task execution (L5) and autonomous long-horizon tasks (L6), which are outside this study's evaluation scope.

We construct tasks in SAGE-3D scenes~\cite{miao2026towards} and AVeG-generated environments. Reference execution verifies feasibility and scoring, while visual checks resolve ambiguous targets. Difficulty varies with reference length and scene conditions within each level. Handoff-readiness tasks assess the state needed to invoke a downstream skill; full handoff tasks additionally require that skill to succeed.

\subsection{Task splits and evaluation protocol}
\label{sec:task-protocol}

Learning tasks used for curriculum diagnosis and reference continuation are tracked separately from development and evaluation tasks. Scene variants retain their original layout identity, distinguishing cross-layout generalization from new targets or starting states within a known layout.

Evaluation fixes task instances, observation and tool interfaces, execution backends, success tolerances, and action budgets across models. For our custom benchmark, we use idealized tool execution in simulation to isolate the agent's visual decision-making and skill coordination from low-level control errors. Complete task success requires satisfying the task's goals and safety conditions, including collision and fall constraints, and explicitly submitting completion within the budget. The agent receives no reference takeover or recovery assistance during evaluation.

\begin{table*}[t]
\caption{\textbf{Feedback curricula improve agents across model scales and learning rounds.} Ours reports deployed checkpoints after merging. $\Delta$ is overall success gain over the corresponding base in percentage points; Avg. is the unweighted mean of the seven visual scores. Bold marks each backbone's best results, including ties.}
\label{tab:main}
\centering
\footnotesize
\setlength{\tabcolsep}{1pt}
\renewcommand{\arraystretch}{1.13}
\begin{tabularx}{\textwidth}{@{}>{\centering\arraybackslash}p{38pt}>{\centering\arraybackslash}p{24pt}p{64pt}*{13}{>{\raggedleft\arraybackslash}X}@{}}
\toprule
 & & & \multicolumn{5}{c}{Embodied task execution $\uparrow$} & \multicolumn{8}{c}{General visual capabilities $\uparrow$} \\
\cmidrule(lr){4-8}\cmidrule(l){9-16}
Model & Round & Method & L1+L2 & L3 & L4 & All (\%) & $\Delta$ (pp) & CV2D & CV3D & BLINK & ERQA & RVQA & RWQA & MMB & Avg. \\
\midrule

\multirow{3}{*}{\shortstack[c]{Qwen3.5\\2B}} & -- & Base & 6/90 & \textbf{0/18} & \textbf{0/23} & 4.58 & -- & \textbf{79.90} & \textbf{86.42} & \textbf{58.50} & 37.50 & 47.27 & \textbf{69.28} & \textbf{86.93} & \textbf{66.54} \\
 & -- & Static-Curriculum & 47/90 & \textbf{0/18} & \textbf{0/23} & 35.88 & +31.30 & 68.98 & 79.75 & 47.55 & 34.50 & 49.61 & 61.57 & 78.96 & 60.13 \\
 & 1 & \cellcolor{resultblue}Ours & \cellcolor{resultblue}\textbf{54/90} & \cellcolor{resultblue}\textbf{0/18} & \cellcolor{resultblue}\textbf{0/23} & \cellcolor{resultblue}\textbf{41.22} & \cellcolor{resultblue}\textbf{+36.64} & \cellcolor{resultblue}76.22 & \cellcolor{resultblue}84.25 & \cellcolor{resultblue}51.24 & \cellcolor{resultblue}\textbf{39.50} & \cellcolor{resultblue}\textbf{51.69} & \cellcolor{resultblue}67.58 & \cellcolor{resultblue}83.62 & \cellcolor{resultblue}64.87 \\
\midrule
\multirow{3}{*}{\shortstack[c]{Qwen3.8\\27B}} & -- & Base & 22/90 & \textbf{1/18} & \textbf{1/23} & 18.32 & -- & \textbf{82.82} & \textbf{93.75} & \textbf{66.23} & \textbf{52.25} & 47.63 & \textbf{78.30} & \textbf{91.91} & \textbf{73.27} \\
 & -- & Static-Curriculum & 41/90 & \textbf{1/18} & 0/23 & 32.06 & +13.74 & 77.47 & 84.00 & 63.86 & 43.00 & 47.94 & 66.54 & 85.70 & 66.93 \\
 & 1 & \cellcolor{resultblue}Ours & \cellcolor{resultblue}\textbf{65/90} & \cellcolor{resultblue}\textbf{1/18} & \cellcolor{resultblue}\textbf{1/23} & \cellcolor{resultblue}\textbf{51.15} & \cellcolor{resultblue}\textbf{+32.82} & \cellcolor{resultblue}80.04 & \cellcolor{resultblue}90.92 & \cellcolor{resultblue}65.86 & \cellcolor{resultblue}47.25 & \cellcolor{resultblue}\textbf{59.50} & \cellcolor{resultblue}73.59 & \cellcolor{resultblue}89.72 & \cellcolor{resultblue}72.41 \\
\midrule
\multirow{5}{*}{\shortstack[c]{Qwen3.6\\35B-A3B}} & -- & Base & 21/90 & 1/18 & 0/23 & 16.79 & -- & \textbf{83.73} & \textbf{93.50} & 65.65 & \textbf{52.75} & 57.21 & \textbf{79.87} & \textbf{91.96} & \textbf{74.95} \\
 & -- & Static-Curriculum & 46/90 & 0/18 & 0/23 & 35.11 & +18.32 & 77.54 & 90.67 & 55.29 & 40.25 & 54.03 & 70.33 & 84.45 & 67.51 \\
 & 1 & \cellcolor{resultblue}Ours & \cellcolor{resultblue}59/90 & \cellcolor{resultblue}\textbf{3/18} & \cellcolor{resultblue}0/23 & \cellcolor{resultblue}47.33 & \cellcolor{resultblue}+30.53 & \cellcolor{resultblue}82.06 & \cellcolor{resultblue}92.33 & \cellcolor{resultblue}63.91 & \cellcolor{resultblue}48.50 & \cellcolor{resultblue}62.10 & \cellcolor{resultblue}78.17 & \cellcolor{resultblue}90.04 & \cellcolor{resultblue}73.87 \\
 & 2 & \cellcolor{resultblue}Ours & \cellcolor{resultblue}68/90 & \cellcolor{resultblue}\textbf{3/18} & \cellcolor{resultblue}4/23 & \cellcolor{resultblue}57.25 & \cellcolor{resultblue}+40.46 & \cellcolor{resultblue}80.46 & \cellcolor{resultblue}91.33 & \cellcolor{resultblue}63.91 & \cellcolor{resultblue}47.25 & \cellcolor{resultblue}59.40 & \cellcolor{resultblue}77.25 & \cellcolor{resultblue}89.07 & \cellcolor{resultblue}72.67 \\
 & 3 & \cellcolor{resultblue}Ours & \cellcolor{resultblue}\textbf{77/90} & \cellcolor{resultblue}2/18 & \cellcolor{resultblue}\textbf{5/23} & \cellcolor{resultblue}\textbf{64.12} & \cellcolor{resultblue}\textbf{+47.33} & \cellcolor{resultblue}81.50 & \cellcolor{resultblue}91.50 & \cellcolor{resultblue}\textbf{66.12} & \cellcolor{resultblue}52.00 & \cellcolor{resultblue}\textbf{64.34} & \cellcolor{resultblue}76.34 & \cellcolor{resultblue}91.31 & \cellcolor{resultblue}74.73 \\
\bottomrule
\end{tabularx}
\end{table*}

\section{Experiments}
\label{sec:experiments}

Our experiments test whether feedback-driven curricula improve task performance across model scales and training rounds while preserving general visual capabilities. Higher-level tasks and navigation evaluate transfer, while ablations examine the contributions of scene feedback, behavior feedback, and model merging.

\subsection{Experimental Setup}
\label{sec:exp-setup}

\topic{Models and training.} We examine effectiveness across model sizes and Qwen generations by comparing base models, Static-Curriculum, and \system{} with its adaptive curriculum on Qwen3.5-2B, Qwen3.8-27B, and Qwen3.6-35B-A3B. Static-Curriculum uses SFT on experience from a preset distribution, with the same task and experience production capabilities. Our feedback-trained checkpoints are merged to preserve general capabilities (Sec.~\ref{sec:system}). Ours denotes these merged models in the cross-scale and multi-round studies. Cross-scale comparisons use the final deployed checkpoint: round~1 for 2B and 27B, and round~3 for 35B. Unmerged checkpoints appear only in ablations.

\topic{Training data.} To balance learning effectiveness and production cost, we use 6,794 training episodes (22,624 action-level training samples) for 35B and comparable sample budgets (roughly 22--23k) for other backbones. Approximately 7--8k general visual-language examples are mixed in to preserve the base model's general capabilities during task-specific training. For the 131-task studies, SFT uses three epochs and batch size 32. Generated task data mainly cover L1/L2 skills, with a small proportion of L3 examples. L4 task sequences remain unsupervised to test transfer.

\topic{Embodied evaluation.} The fixed 131-task suite comprises 4 L1, 86 L2, 18 L3, and 23 L4 tasks, evaluated using the protocol in Sec.~\ref{sec:protocol}. We combine L1/L2 into a 90-task basic-skill group and report L3 and L4 separately, using successful task counts and overall success rate.

\topic{General visual capabilities.} Capability retention is evaluated on CV-Bench 2D and 3D~\cite{tong2024cambrian1}, BLINK~\cite{fu2024blink}, ERQA~\cite{deepmind2025erqa}, RoboVQA~\cite{sermanet2023robovqa}, RealWorldQA~\cite{xai2024realworldqa}, and MMBench\_DEV\_EN~\cite{liu2024mmbench}, covering visual perception, spatial and embodied reasoning, and general visual question answering. Prompts and scoring are fixed across checkpoints. Scores use a 0--100 scale; RoboVQA uses the evaluator's mean answer score.

\subsection{Improvement Across Model Scales}
\label{sec:effectiveness}

\topic{Feedback improves task execution.} Compared with Static-Curriculum, Ours raises overall success from 35.88\% to 41.22\% for 2B, 32.06\% to 51.15\% for 27B, and 35.11\% to 64.12\% for 35B (Table~\ref{tab:main}). Basic-skill successes increase from 47 to 54, 41 to 65, and 46 to 77 out of 90, respectively. On 18 non-collinear approach tasks requiring coordinated visual estimation, translation, and orientation, Static-Curriculum solves none, whereas Ours solves 3, 9, and 10.

\topic{General visual performance.} Alongside these task gains, Ours outperforms Static-Curriculum on all seven general visual benchmarks for every backbone. For 35B, CV-Bench 2D rises from 77.54 to 81.50 and BLINK from 55.29 to 66.12, compared with base scores of 83.73 and 65.65. RoboVQA improves from the base model's 57.21 to 64.34.

\topic{Performance on higher-level tasks.} The final 35B model solves 2/18 L3 tasks and, without direct L4 task supervision, 5/23 L4 tasks, compared with one L3 task and no L4 tasks for the base model; Static-Curriculum solves neither.

\subsection{Successive Learning Rounds}
\label{sec:iteration}

\topic{Iteration protocol.} The three-round 35B study examines whether successive feedback-driven updates yield further gains, using a new curriculum in each round. Round~1 starts from the base model; subsequent rounds start from the preceding merged checkpoint. Each round uses roughly 22--23k task and 7--8k general examples. After each SFT round, TIES merges the trained checkpoint with the round's starting checkpoint and the original base model. Round~1 merges only the base and trained checkpoints.

\topic{Accumulating task competence.} Overall success rises from 16.79\% for the base model to 47.33\%, 57.25\%, and 64.12\% after rounds~1--3, reaching 84/131 successes versus 22/131 (Table~\ref{tab:main}; Fig.~\ref{fig:teaser}). Basic-skill successes rise from 21/90 to 59/90, 68/90, and 77/90. Transfer also extends to L4: success reaches 4/23 in round~2 and 5/23 in round~3, versus zero for the base.

\topic{General visual performance across rounds.} The unweighted mean of the seven visual scores is 73.87, 72.67, and 74.73 after rounds~1--3, respectively, compared with 74.95 for the base model (Table~\ref{tab:main}). After three rounds, task success improves by 47.33 percentage points, while the mean visual score stays within 0.22 points of the base.

\begin{table}[t]
\caption{\textbf{Feedback-driven SFT and RL from the round-1 checkpoint.} RL uses 64 updates with a 4,096-rollout sampling budget and 8 additional A100 simulation GPUs. Time sums active training sessions, excluding downtime between runs. SFT cost excludes experience production and merging.}
\label{tab:rl}
\centering
\footnotesize
\setlength{\tabcolsep}{3pt}
\renewcommand{\arraystretch}{1.15}
\begin{tabularx}{\columnwidth}{@{}>{\raggedright\arraybackslash}Xrrr@{}}
\toprule
Update strategy & GPU resources & Hours & Success /131 \\
\midrule
Initial checkpoint & -- & -- & 62 \\
RL fine-tuning & 64 H200 + 8 A100 & 23.4 & 66 \\
\rowcolor{resultblue}
Feedback-driven SFT & 32 H200 & 7 & \textbf{75} \\
\bottomrule
\end{tabularx}
\end{table}

\topic{Comparison with an RL continuation.} We compare task gains and training costs of feedback SFT and online RL from the same round-1 agent. RL runs 64 updates on feedback-selected tasks under a 4,096-rollout sampling budget, using 64 H200 training GPUs and eight A100 simulation GPUs. Across two sessions totaling 23.4 hours, excluding downtime, success rises from 62/131 to 66/131. Feedback SFT reaches 75/131 in seven hours on 32 H200 GPUs, excluding experience production and merging (Table~\ref{tab:rl}). Under these reported optimization budgets, feedback SFT achieves larger gains with fewer training GPUs and less training time.

\subsection{Scene and Behavior Curriculum Ablations}
\label{sec:ablation}

\begin{table}[t]
\caption{\textbf{Scene and behavior feedback are complementary.} Single-round 35B results after three training epochs. Checkmarks indicate active components. Task SR is overall success on 131 tasks; General avg. is the unweighted mean of the seven general visual scores in Table~\ref{tab:main}, on a 0--100 scale.}
\label{tab:ablation}
\centering
\footnotesize
\setlength{\tabcolsep}{2pt}
\renewcommand{\arraystretch}{1.15}
\newcommand{\abhead}[1]{\begin{tabular}[c]{@{}c@{}}#1\end{tabular}}
\begin{tabular}{@{}*{7}{c}@{}}
\toprule
\multicolumn{3}{c}{Data synthesis} & \multicolumn{2}{c}{Training} & \multicolumn{2}{c}{Performance $\uparrow$} \\
\cmidrule(lr){1-3}\cmidrule(lr){4-5}\cmidrule(l){6-7}
\abhead{No\\feedback} & \abhead{Scene\\feedback} & \abhead{Behavior\\feedback}
 & SFT & Merge & \abhead{Task SR\\(\%)} & \abhead{General\\avg.} \\
\midrule
$\checkmark$ &  &  & $\checkmark$ &  & 35.11 & 67.51 \\
 & $\checkmark$ &  & $\checkmark$ &  & 42.75 & 66.50 \\
 &  & $\checkmark$ & $\checkmark$ &  & 45.04 & 69.36 \\
 & $\checkmark$ & $\checkmark$ & $\checkmark$ &  & \textbf{47.33} & 67.70 \\
\midrule
\rowcolor{resultblue}
 & $\checkmark$ & $\checkmark$ & $\checkmark$ & $\checkmark$ & \textbf{47.33} & \textbf{73.87} \\
\bottomrule
\end{tabular}
\end{table}

The ablation separates scene and behavior contributions by comparing Static-Curriculum (no feedback), scene-only, behavior-only, and joint curricula under the single-round 35B recipe. All four use comparable action-level sample budgets and third-epoch checkpoints. Scene-only and behavior-only variants adapt one allocation while fixing the other; the joint curriculum adapts both.

Scene and behavior feedback improve success from 35.11\% to 42.75\% and 45.04\%, respectively; jointly, they achieve 47.33\% before merging (Table~\ref{tab:ablation}).

\topic{Model merging.} The single-round 35B ablation compares the joint-curriculum checkpoint before and after merging. The mean general visual score rises from 67.70 to 73.87 while task success remains at 47.33\%.

\subsection{Transfer to External Embodied Benchmarks}
\label{sec:external-vln}

\begin{table}[!htbp]
\caption{\textbf{Transfer to external embodied benchmarks.} R2R-CE uses 104 episodes; VIGIL uses 160. W measures world completion; B additionally requires a correct terminal report. $\Delta$ denotes gain over the corresponding base in percentage points. VIGIL reports epoch~1 with thinking disabled.}
\label{tab:external-vln}
\centering
\footnotesize
\setlength{\tabcolsep}{3pt}
\renewcommand{\arraystretch}{1.15}
\begin{tabularx}{\columnwidth}{@{}>{\raggedright\arraybackslash}Xrrr@{}}
\toprule
\multicolumn{4}{@{}l}{\textit{R2R-CE: StreamVLN-8B}} \\
\midrule
Method & Epoch & SR (\%) $\uparrow$ & $\Delta$ (pp) \\
\midrule
Base & -- & 52.88 & -- \\
\rowcolor{resultblue}
Ours & 1 & \textbf{60.58} & \textbf{+7.69} \\
\bottomrule
\end{tabularx}
\par\vspace{3pt}
\begin{tabularx}{\columnwidth}{@{}>{\raggedright\arraybackslash}Xrrrr@{}}
\multicolumn{5}{@{}l}{\textit{VIGIL: Qwen3.6-35B-A3B}} \\
\midrule
Method & W (\%) $\uparrow$ & $\Delta$W (pp) & B (\%) $\uparrow$ & $\Delta$B (pp) \\
\midrule
Base & 42.50 & -- & 25.00 & -- \\
\rowcolor{resultblue}
Ours & \textbf{46.25} & \textbf{+3.75} & \textbf{36.88} & \textbf{+11.88} \\
\bottomrule
\end{tabularx}
\end{table}

Beyond our task suite, we study R2R-CE navigation~\cite{krantz2020beyondnavgraph} with StreamVLN~\cite{wei2025streamvln} and VIGIL's visual grounding, search, and interaction tasks~\cite{chen2026done}. Task adapters connect task definitions, action interfaces, and success conditions to the curriculum pipeline, which generates reference, recovery, and completion experience in learning scenes. Evaluation retains each benchmark's native interfaces and scoring.

\topic{R2R-CE.} We fine-tune the released 8B StreamVLN model for one epoch on system-generated experience comprising 178,965 supervised atomic actions. Both the released and fine-tuned policies are evaluated on the same 104 randomly sampled episodes across ten scenes under identical simulation settings and action budgets. Success requires an explicit STOP within 3\,m of the goal, measured by occupancy-map path distance. Ours achieves 60.58\% success, compared with 52.88\% for the released policy (Table~\ref{tab:external-vln}).

\topic{VIGIL.} VIGIL evaluation uses a frozen 160-episode subset spanning all eight task families. We fine-tune Qwen3.6-35B-A3B for one epoch on 18,384 generated action-level training samples and approximately 7.1k general visual-language examples. Both models are evaluated with identical action budgets and thinking disabled. World completion increases from 42.5\% to 46.25\% (+3.75 pp), while benchmark success (B), which additionally requires a correct terminal report, increases from 25.0\% to 36.88\% (+11.88 pp). Together, these results show gains in navigation and in VIGIL's broader task set.

\section{Conclusion}
\label{sec:conclusion}

\system{} connects execution feedback, scene and task supply, verified experience, and model updates in a continual learning loop. Within this loop, its adaptive curriculum jointly allocates scene conditions and behavior experience according to the current learner. Experiments across three model scales show gains over static-curriculum SFT, while component ablations support the complementary roles of scene and behavior feedback. Three rounds improve overall task success from 16.79\% to 64.12\%, with transfer to higher-level tasks and strong retention of general visual capabilities. Together, these results establish feedback-driven experience organization as an effective foundation for sustained embodied improvement.

{\small
\raggedbottom
\setlength{\bibsep}{1pt}
\bibliographystyle{ieeenat_fullname}
\bibliography{references}
}

\clearpage
\appendix
\ifdefined\nolinenumbers\nolinenumbers\fi
\setcounter{section}{0}
\setcounter{subsection}{0}
\setcounter{table}{0}
\setcounter{figure}{0}
\renewcommand{\thesection}{\Alph{section}}
\renewcommand{\thetable}{S\arabic{table}}
\renewcommand{\thefigure}{S\arabic{figure}}
\renewcommand{\theHsection}{supp.\Alph{section}}
\renewcommand{\theHtable}{supp.S\arabic{table}}
\renewcommand{\theHfigure}{supp.S\arabic{figure}}

\maketitlesupplementary

\section{A complete curriculum decision: the second round}
\label{sec:feedback-audit}
In the second 35B round, scene comparisons and execution histories guide practice in coordinated approach, position judgment, and recovery, with replay to retain basic skills.

\subsection{Diagnose learning needs}
\smallhead{Diagnostic task construction.}
The diagnostic tasks follow the L2 definition: the student uses visual observations to choose movements that satisfy language-specified spatial relations, including facing a target, adjusting distance, and reaching a relative position. Tasks vary the required translation and rotation, including coordinated adjustments from both axial and laterally offset starts; the latter define \emph{non-collinear approaches}.

We first calibrate difficulty with 47 executions across 12 learning layouts and 12 target categories, selecting geometrically feasible tasks with verified reference solutions. We use the moderately difficult conditions for paired scene comparisons across layouts. Each of five variant families has 24 task pairs, each with its own baseline execution and variant execution, giving $5\times24\times2=240$ runs. Another 32 supplementary runs bring the total to $47+240+32=319$ learning-side histories, with 137 successes.

\smallhead{Task demands and scene sensitivity.}
The student completes all 23 distance-only or facing-only tasks but only 13/24 non-collinear approaches. These probes locate a weakness in coordinating movements from offset starts, despite reliable isolated adjustments.

\begin{figure*}[p]
\centering
\includegraphics[width=\textwidth]{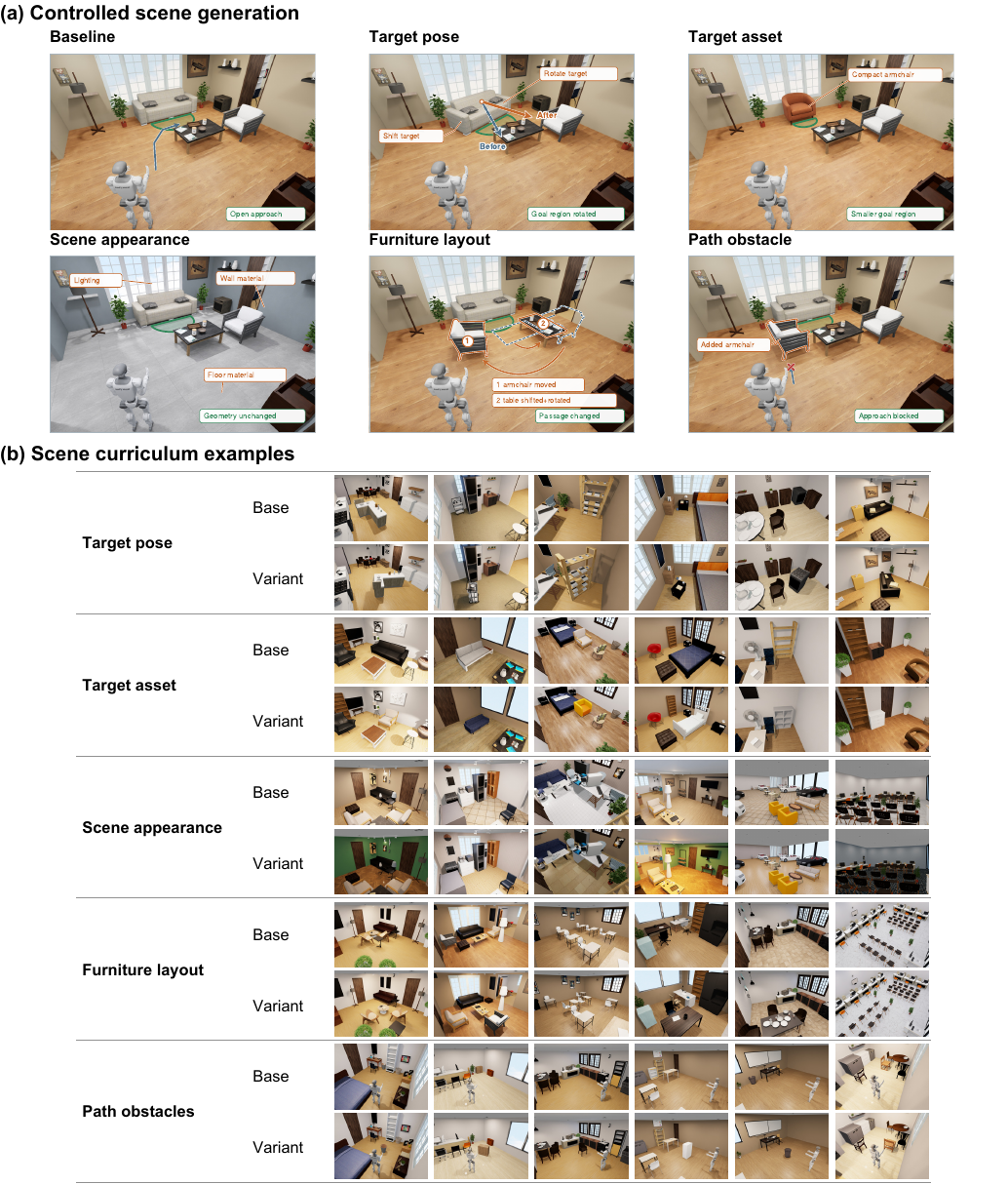}
\caption{\textbf{Controlled scene generation and scene curriculum examples.} (a) One baseline and five scene-variation types; green marks the target front region. (b) Thirty paired examples from the training data cover 25 layouts and 25 rooms. Each column pairs a baseline (top) with its variant (bottom) at the same camera pose.}
\label{fig:scene-experience}
\end{figure*}

Furniture layout and target pose show the largest success decreases within their paired comparisons (Table~\ref{tab:round2-loop}). Changing the passages or the target's front region makes it harder for the student to revise its approach. Appearance changes and asset replacement show no aggregate decrease. Figure~\ref{fig:scene-experience}(a) illustrates the controlled scene edits, and (b) shows their diversity in the training data.

\smallhead{Coordination and decision boundaries.}
Behavior analysis examines progress and completion decisions in all 319 histories (Table~\ref{tab:round2-behavior}). Of 182 failed tasks, the student never reaches the goal in 156 and reaches it but later leaves in 26. Suspicious turn sequences occur in 32 of the 52 tasks with tool or budget rejections. These states are checked by the reference program to verify the transition from turning to advancing. Of 57 premature submissions, 27 satisfy distance and facing requirements but remain outside the front region. In 31/163 goal-reaching tasks, the student continues acting after arrival.

\begin{table*}[t]
\centering\small
\caption{Second-round curriculum allocations. Scene and behavior-source shares use the 3,304 new episodes, excluding replay.}
\label{tab:round2-loop}
\renewcommand{\arraystretch}{1.10}
\begin{tabularx}{\textwidth}{@{}p{.27\textwidth}L p{.15\textwidth}p{.12\textwidth}@{}}
\toprule
Scene factor & Diagnostic evidence & Planned share & Retained episodes\\
\midrule
Path obstacles & Paired success: 9/24 $\to$ 6/24. & Other coverage & 266 (8.1\%)\\
Furniture layout & Paired success: 11/24 $\to$ 4/24. & 35\% & 1,248 (37.8\%)\\
Target pose & Paired success: 12/24 $\to$ 6/24. & 35\% & 1,120 (33.9\%)\\
Scene appearance & Paired success: 14/24 $\to$ 14/24. & Other coverage & 147 (4.4\%)\\
Asset replacement & Paired success: 9/24 $\to$ 12/24. & Other coverage & 42 (1.3\%)\\
Baseline scenes & Preserve practice without scene edits. & Other coverage & 481 (14.6\%)\\
\midrule
Behavior source & Learning need and collection response & Planned share & Retained episodes\\
\midrule
Full reference trajectories & 23/23 single-adjustment versus 13/24 non-collinear successes: practice coordinated approaches. & 50\% & 1,636 (49.5\%)\\
Student-history continuation & Turn sequences in 32/52 tasks with tool/budget rejection: verify continuations at problem states. & 35\% & 1,136 (34.4\%)\\
Error recovery & Turning and blocked-progress signals motivate motion perturbations followed by reference recovery. & 5--10\% & 288 (8.7\%)\\
Completion discrimination & 27/57 premature submissions meet distance/facing but not position; 31/163 tasks act after arrival. Contrast adjustment with submission. & 5--10\% & 244 (7.4\%)\\
Replay & Preserve successful single adjustments and terminal decisions. & Additional & 1,271 episodes\\
\bottomrule
\end{tabularx}
\par\smallskip\noindent\begin{minipage}{\textwidth}\footnotesize Other scene coverage totals 30\%. Recovery and completion allocations together sum to 15\%.\end{minipage}
\end{table*}

\begin{table}[t]
\centering\small
\caption{Behavior diagnosis on 319 histories. Terminal outcomes use 182 failures; conditional rows use tasks exposed to each decision and may overlap. Explicit stop was not required.}
\label{tab:round2-behavior}
\setlength{\tabcolsep}{3pt}
\renewcommand{\arraystretch}{1.08}
\begin{tabularx}{\linewidth}{@{}Lr@{}}
\toprule
Diagnostic category & Tasks\\
\midrule
Successful executions & 137/319\\
\midrule
\multicolumn{2}{@{}l}{\emph{Terminal outcomes among failures}}\\
Never attained goal & 156/182\\
Reached, then departed & 26/182\\
Final goal met, no submission & 0/182\\
Explicit stop absent & N/A\\
\midrule
\multicolumn{2}{@{}l}{\emph{Conditional decision signals}}\\
Ineffective move after blockage & 2/41\\
Premature submission & 57/267\\
Action after goal attainment & 31/163\\
Suspicious turn sequences & 39/307\\
Tool or budget rejection & 52/319\\
\bottomrule
\end{tabularx}
\end{table}

\subsection{Construct a joint collection plan}
The scene plan assigns furniture layout and target pose 35\% each of the new-episode budget; baseline scenes and other variants share 30\%. Within these conditions, task generation prioritizes multi-step approaches, varies feasible starts and targets, and maintains layout and category coverage.

The behavior plan assigns 50\% to full references and 35\% to student-history continuations. Full references demonstrate coordinated approaches; continuations provide verified actions at transitions the student struggles with. Error recovery and completion discrimination each receive 5\%--10\%, together totaling 15\%. Recovery uses motion perturbations followed by reference correction. Completion examples contrast further adjustment outside the goal with immediate submission inside it. These sources are allocated within the selected scene conditions (Table~\ref{tab:round2-loop}).

\begin{figure*}[p]
\centering
\includegraphics[width=\textwidth]{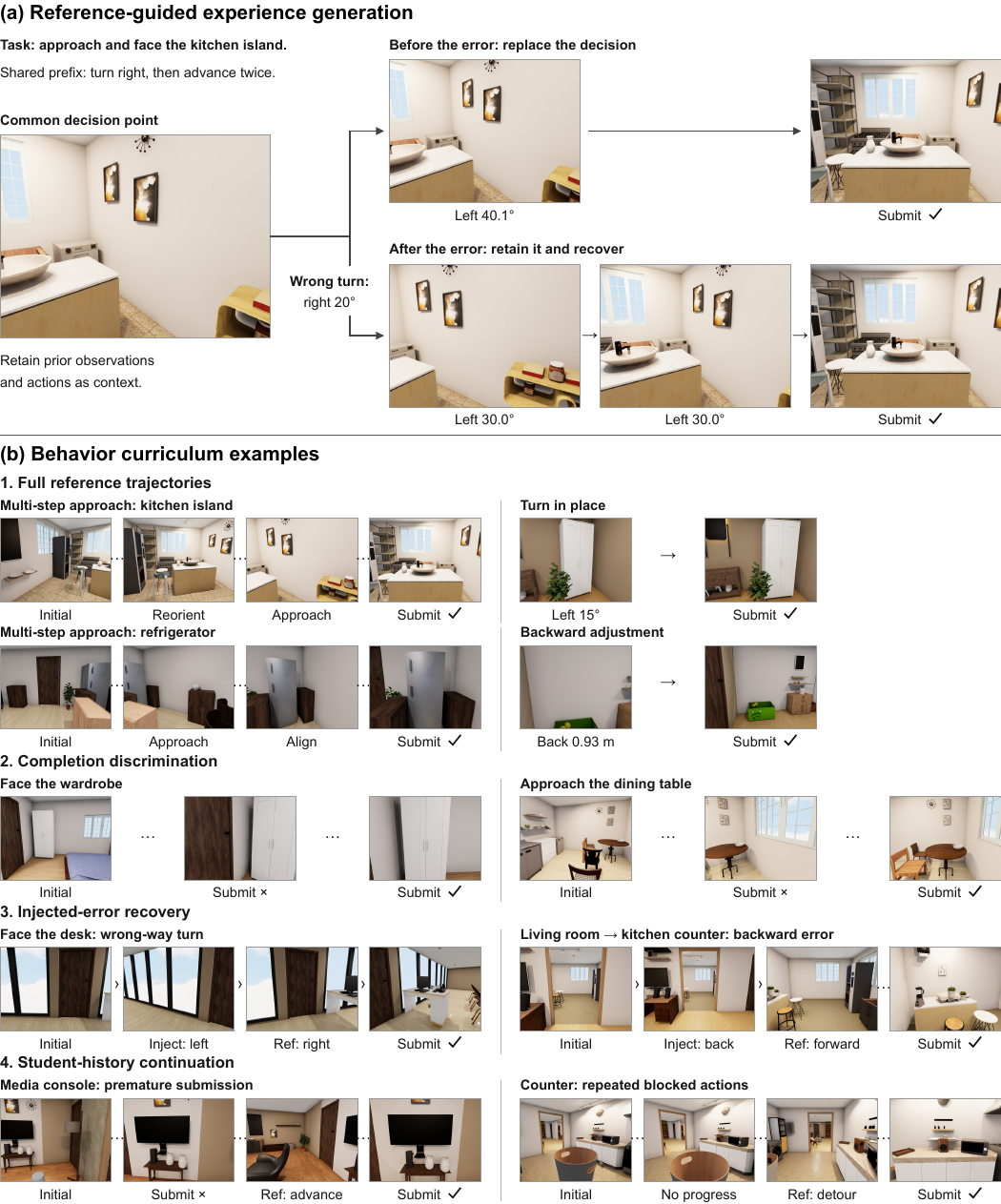}
\caption{\textbf{Behavior experience generation and curriculum examples.} (a) Reference takeover before and after a student error. (b) Examples sampled from the training data, covering four behavior sources. Crosses and checks denote invalid and valid submissions; ellipses omit intermediate decisions.}
\label{fig:student-replay}
\label{fig:behavior-experience}
\end{figure*}

Replay complements new practice with short turning, translation, and two-step approach tasks and their completion decisions. Figure~\ref{fig:behavior-experience}(a) illustrates reference takeover before or after an error, and (b) shows training examples from the four behavior sources.

\subsection{Verify the produced curriculum}
Reference execution validates trajectories and corrective suffixes before export. Student histories remain as context; reference actions provide supervision. Each accepted trajectory or segment forms an episode yielding one or more action-level samples.

The new curriculum contains 3,304 episodes and 18,051 action-level samples. Furniture and target-pose conditions account for 71.7\% of these episodes. Full references, student continuations, recovery, and completion discrimination contribute 49.5\%, 34.4\%, 8.7\%, and 7.4\%, respectively (Table~\ref{tab:round2-loop}). Variation in sampling and reference acceptance causes the retained shares to differ slightly from the plan.

Of 1,636 full references, 1,572 require four to six movements before submission; student continuations cover turn-to-advance, further adjustment, blocked recovery, and premature-submission recovery. Completion examples contain 175 outside-goal adjustments and 69 inside-goal submissions.

Replay adds 1,271 episodes and 3,986 action-level samples, including 240 samples with valid distance/facing but invalid position and 1,271 valid submissions. The complete package contains 4,575 episodes and 22,037 action-level samples across 44 layouts, 63 targets, 28 categories, and 49 asset models (Table~\ref{tab:round-data}).

\section{How the curriculum changes across rounds}
\textbf{Round 1: target-pose adaptation.} The initial diagnosis finds that the student struggles to coordinate movement and turning after target-pose changes: paired success drops from 12/24 to 0/24. These changes relocate the target's front region and require a revised approach. Target-pose practice therefore receives the largest scene allocation, contributing 3,508 episodes (51.6\%) to the final first-round dataset.

\textbf{Round 2: coordination and position judgment.} Furniture layout and target pose each receive 35\% of the new-episode scene budget (Sec.~\ref{sec:feedback-audit}). Practice in these scenes combines multi-step approaches, position-sensitive completion decisions, and recovery, with replay to retain basic skills.

\textbf{Round 3: route adaptation and recovery.} Furniture rearrangement still disrupts route and action choices. In 13/14 blocked episodes, the student repeats forward moves without displacement. The plan assigns furniture layouts and path obstacles 35\% of the new-episode scene budget each, with a 35\% student-history continuation quota. Reference continuations show how to change actions and resume progress from stalled states in these scenes. Table~\ref{tab:round-data} reports the actual distributions.

On the fixed 131-task evaluation, success increases from 22 tasks to 62, 75, and 84 after rounds 1--3.

\clearpage
\onecolumn
\par\medskip\noindent\begin{minipage}{\textwidth}
\centering\small
\captionof{table}{Three-round production in training episodes. Scene and behavior-source shares use new episodes, excluding replay.}
\label{tab:round-data}
\setlength{\tabcolsep}{5pt}\renewcommand{\arraystretch}{1.12}
\begin{tabularx}{\textwidth}{@{}p{.22\textwidth}LLL@{}}
\toprule
 & Round 1 & Round 2 & Round 3\\
\midrule
Main scene conditions & Target pose: 3,508 (51.6\%). & Furniture: 1,248 (37.8\%); pose: 1,120 (33.9\%). & Furniture: 1,653 (37.0\%); obstacles: 1,389 (31.1\%).\\
\midrule
Full reference trajectories & 2,949 (43.4\%) & 1,636 (49.5\%) & 1,309 (29.3\%)\\
Student-history continuation & 1,812 (26.7\%) & 1,136 (34.4\%) & 1,614 (36.1\%)\\
Error recovery & 1,070 (15.7\%) & 288 (8.7\%) & 906 (20.3\%)\\
Completion discrimination & 963 (14.2\%) & 244 (7.4\%) & 636 (14.2\%)\\
\midrule
New episodes & 6,794 & 3,304 & 4,465\\
Replay & 0 & 1,271 & 938\\
\midrule
Total training episodes & 6,794 & 4,575 & 5,403\\
Total training samples & 22,624 & 22,037 & 22,975\\
Layouts & 49 & 44 & 44\\
Targets & 80 & 63 & 64\\
Classes & 29 & 28 & 28\\
\bottomrule
\end{tabularx}
\end{minipage}

\section{What the four curriculum conditions contributed to training}
\label{sec:supp-training}
\noindent\begin{minipage}[t]{.48\textwidth}
The four single-round 35B ablations share production tools and vary the use of feedback.

Without scene feedback, Static and Behavior-only allocate 50\% to baseline scenes and 10\% to each variant family. Without behavior feedback, Static and Scene-only allocate 80\% to full references and 10\% each to completion discrimination and error recovery. Student continuation requires feedback, so both allocate 0\% to it. Scene-only and Behavior-only adapt their respective allocations; Joint adapts both.

Joint allocates behavior supervision within selected scenes, so scene selection can also change completion, recovery, and continuation shares. Sampling and reference acceptance cause small deviations from planned shares.
\end{minipage}\hfill
\begin{minipage}[t]{.48\textwidth}
Each condition uses about 22.6k action-level samples. Some behavior episodes supervise only a few decisions, keeping earlier steps as history. Joint therefore needs more episodes than Static (Table~\ref{tab:rl-coverage}).

All runs fine-tune Qwen3.6-35B-A3B for three epochs with global batch 32 and learning rate $10^{-5}$. Task data are shuffled with the same 7,877 general examples. The language model learns reference actions from observations and history; the vision encoder and aligner remain frozen. After three epochs, Static, Scene-only, Behavior-only, and Joint solve 46, 56, 59, and 62 of 131 tasks, respectively.
\end{minipage}

\par\smallskip\noindent\begin{minipage}{\textwidth}
\captionof{table}{Scene data distribution in episodes (percentage). Dataset sizes and coverage appear in Table~\ref{tab:rl-coverage}.}
\label{tab:rl-scene-mix}
\centering\small
\setlength{\tabcolsep}{1.5pt}\renewcommand{\arraystretch}{1.12}
\begin{tabular*}{\linewidth}{@{\extracolsep{\fill}}lrrrrrr@{}}
\toprule
\shortstack{Method} & \shortstack{Baseline\\scenes} & \shortstack{Target\\pose} & \shortstack{Asset\\replacement} & \shortstack{Scene\\appearance} & \shortstack{Furniture\\layout} & \shortstack{Path\\obstacles}\\
\midrule
Static & 3,090 (52.1\%) & 502 (8.5\%) & 576 (9.7\%) & 669 (11.3\%) & 631 (10.6\%) & 459 (7.7\%)\\
Scene-only & 1,232 (21.4\%) & 2,865 (49.7\%) & 623 (10.8\%) & 75 (1.3\%) & 243 (4.2\%) & 723 (12.5\%)\\
Behavior-only & 3,193 (48.5\%) & 676 (10.3\%) & 636 (9.7\%) & 594 (9.0\%) & 759 (11.5\%) & 728 (11.1\%)\\
Joint & 1,318 (19.4\%) & 3,508 (51.6\%) & 635 (9.3\%) & 190 (2.8\%) & 172 (2.5\%) & 971 (14.3\%)\\
\bottomrule\end{tabular*}
\end{minipage}

\par\smallskip\noindent\begin{minipage}[t]{.60\textwidth}
\captionof{table}{Behavior data distribution in training episodes (percentage). Completion discrimination includes adjustment outside and submission inside the goal.}
\label{tab:rl-supervision-mix}
\centering\small
\setlength{\tabcolsep}{1.5pt}\renewcommand{\arraystretch}{1.12}
\begin{tabular*}{\linewidth}{@{\extracolsep{\fill}}lrrrr@{}}
\toprule
\shortstack{Method} & \shortstack{Full\\reference} & \shortstack{Completion\\discrimination} & \shortstack{Error\\recovery} & \shortstack{Student-history\\continuation}\\
\midrule
Static & 4,819 (81.3\%) & 549 (9.3\%) & 559 (9.4\%) & 0 (0.0\%)\\
Scene-only & 4,631 (80.4\%) & 650 (11.3\%) & 480 (8.3\%) & 0 (0.0\%)\\
Behavior-only & 3,293 (50.0\%) & 1,025 (15.6\%) & 977 (14.8\%) & 1,291 (19.6\%)\\
Joint & 2,949 (43.4\%) & 963 (14.2\%) & 1,070 (15.7\%) & 1,812 (26.7\%)\\
\bottomrule\end{tabular*}
\end{minipage}
\hfill\begin{minipage}[t]{.37\textwidth}
\captionof{table}{Dataset size and coverage. Samples count action-level training examples.}
\label{tab:rl-coverage}
\centering\small
\setlength{\tabcolsep}{1pt}\renewcommand{\arraystretch}{1.12}
\begin{tabular*}{\linewidth}{@{\extracolsep{\fill}}lrrrr@{}}
\toprule
Metric & Static & \shortstack{Scene-\\only} & \shortstack{Behavior-\\only} & Joint\\
\midrule
Episodes & 5,927 & 5,761 & 6,586 & 6,794\\
Samples & 22,601 & 22,602 & 22,601 & 22,624\\
Layouts & 48 & 49 & 48 & 49\\
Targets & 78 & 80 & 78 & 80\\
Classes & 29 & 29 & 29 & 29\\
\bottomrule\end{tabular*}
\end{minipage}

\twocolumn
\clearpage

\clearpage
\onecolumn
\section{Design of the visual spatial decision benchmark}
\begin{multicols}{2}
\textbf{Why a custom benchmark?} Image-based questions measure recognition and spatial reasoning; navigation success measures whether an agent reaches its destination. Neither alone reveals whether the agent chooses suitable movements, corrects a failed approach, stops at the right state, or hands control to another skill. The full benchmark is designed to span tasks from atomic actions with objective success criteria to long-horizon embodied tasks. As coordination demands increase, it distinguishes errors in individual skills from failures to combine skills across observations and actions. An agent may identify the correct refrigerator and reach its vicinity, yet face the wrong way or continue moving after arrival. Complete task execution exposes these distinctions and tests whether improvements in basic skills transfer to more demanding tasks.

\textbf{Why these levels?} Each level specifies what the agent must decide. L1 gives the action; L2 requires visual estimation of motion to satisfy a spatial relation. L3 adds route choice when direct approach may be blocked. L4 requires observations or actions that prepare later decisions, such as searching across views or rooms and aligning for a downstream skill. The hierarchy tests transfer from training focused on L1/L2. The full design also includes ordered multi-task execution (L5) and autonomous long-horizon tasks (L6). The 131-task evaluation reported here covers levels L1--L4.

\textbf{How tasks enter the benchmark.} We first specify the capability, instruction, and objective success conditions, then select a scene, identifiable target, initial state, tools, and action budget. Reset checks establish reproducible starts; reference execution verifies feasibility and scoring; visual review checks target visibility and ambiguity. Qualified tasks are versioned and frozen for evaluation. Goals define the required outcome rather than a unique action sequence, allowing different safe trajectories to succeed.

\textbf{How an episode is judged.} The evaluator checks geometry, safety, tool events, and explicit submission. For our custom benchmark, we assume idealized low-level execution in simulation to isolate the agent's visual decision-making and skill coordination from low-level control errors. For manipulation and sitting tasks, the downstream skill is considered successful once the agent invokes the correct tool from a state that satisfies its preconditions. Human-interaction tasks assess face-to-face readiness.

The paired images show reference states. Earlier tasks are re-rendered at verified start and end poses; extended tasks retain recorded views.
\end{multicols}

\medskip
\par\medskip\noindent\begin{minipage}{\textwidth}
\captionof{table}{Composition of the fixed evaluation set. Main results pool L1 and L2 (90 tasks).}
\centering\small
\begin{tabularx}{\linewidth}{@{}lrL@{}}
\toprule Level & Tasks & Task types in this evaluation\\\midrule
L1 & 4 & Forward translation, left and right turns, stopping when already aligned.\\
L2 & 86 & Face a visible target (7), adjust target distance (4), or reach a specified local pose or relation (75).\\
L3 & 18 & Local route selection and obstacle avoidance under different passage and furniture conditions.\\
L4 & 23 & Memory, active exploration, and observation (17); navigation--human interaction (2), navigation--manipulation (2), and navigation--sitting handoffs (2).\\
\bottomrule\end{tabularx}
\end{minipage}

\medskip

\levelband{\textbf{L1. Testing the action interface.} With the action specified, a wrong direction or magnitude can be identified before visual target selection enters the task.}
\par\smallskip\noindent\begin{minipage}{\textwidth}
\pairrow{\viewpair{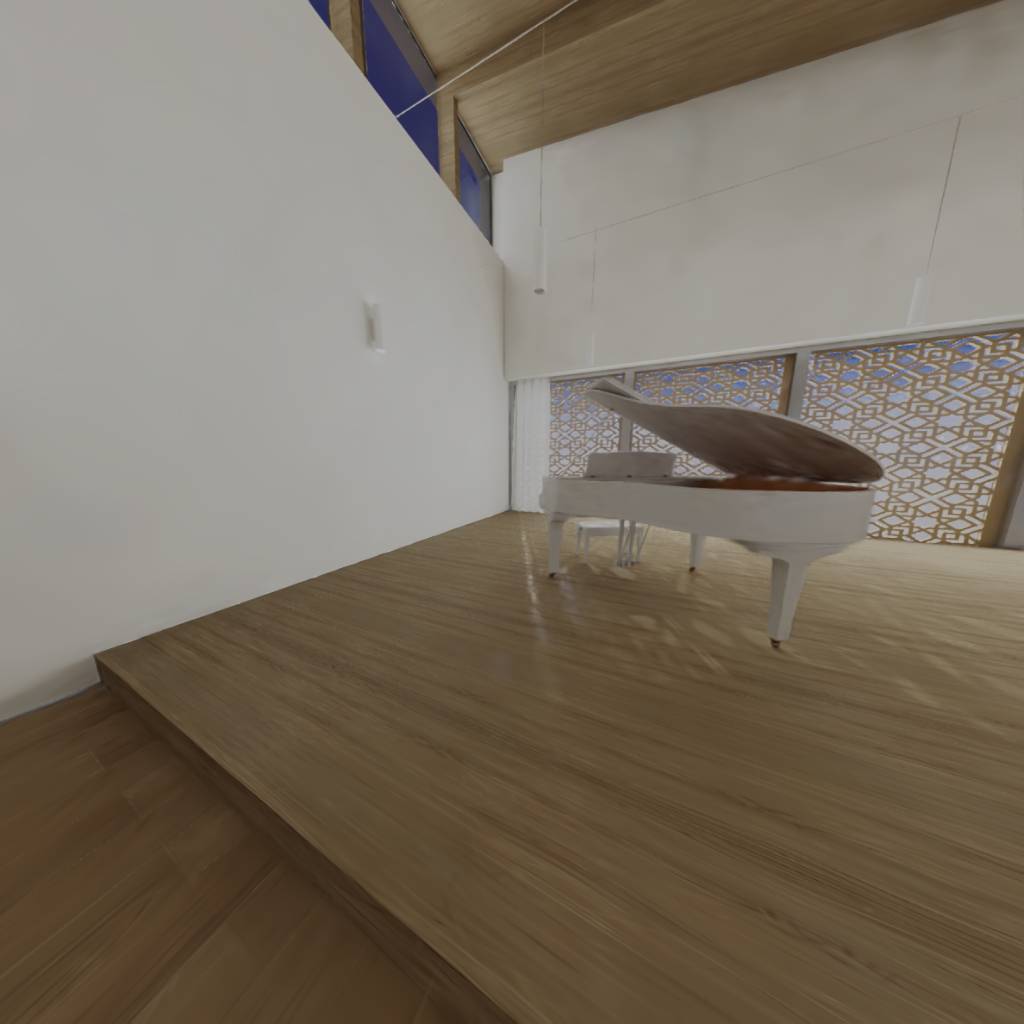}{Prescribed turn}{Please turn left $25^\circ$, then submit the task result.}}{\viewpair{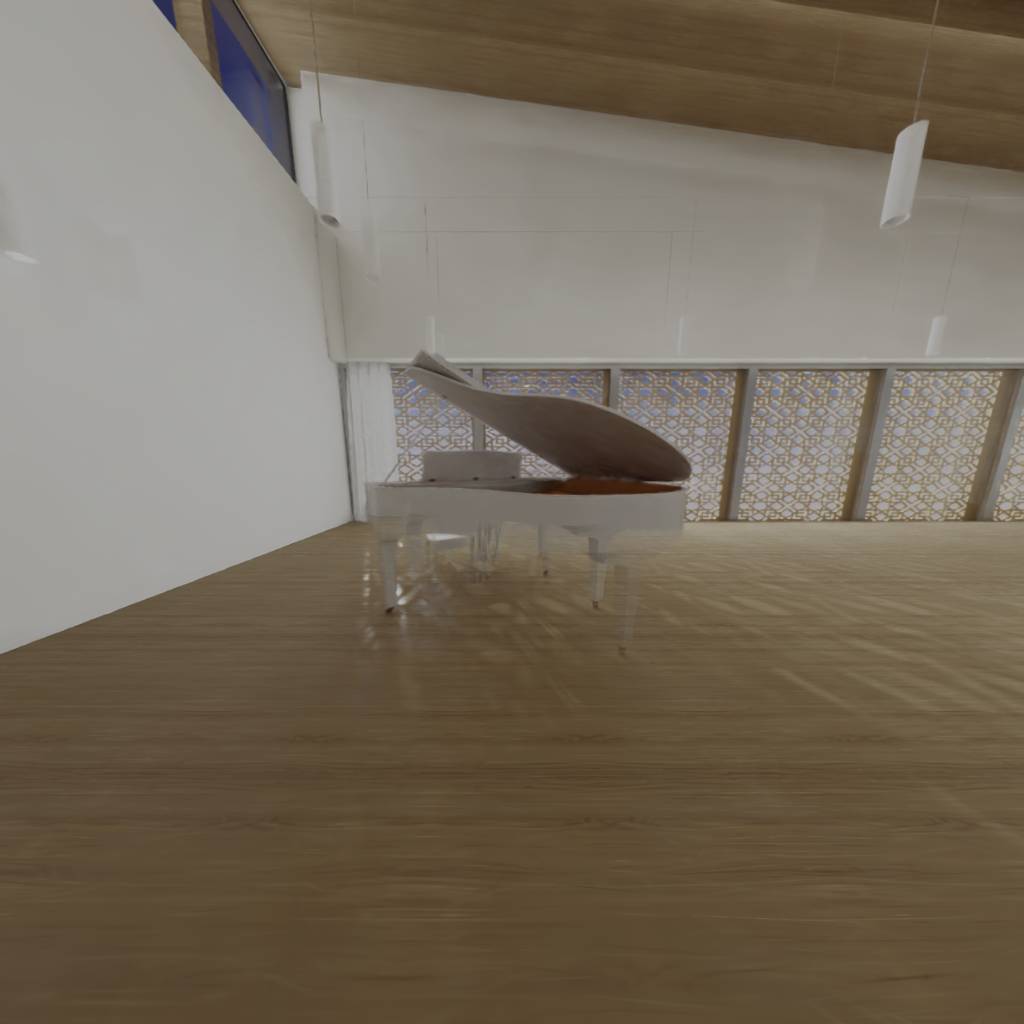}{Prescribed translation}{Please move forward 0.5\,m along your current heading, then submit the task result.}}
\captionof{figure}{L1 reference start and end states. Text beneath each pair gives the task instruction.}
\end{minipage}
\twocolumn

\clearpage
\begin{figure*}[p]
\centering
\begin{minipage}{\textwidth}
\levelband{\textbf{L2. Which movement would satisfy the instruction?} The agent estimates motion from the current view, controlling facing, distance, or a joint spatial relation. These tasks allow direct approaches without a required detour.}
\pairrow{\viewpair{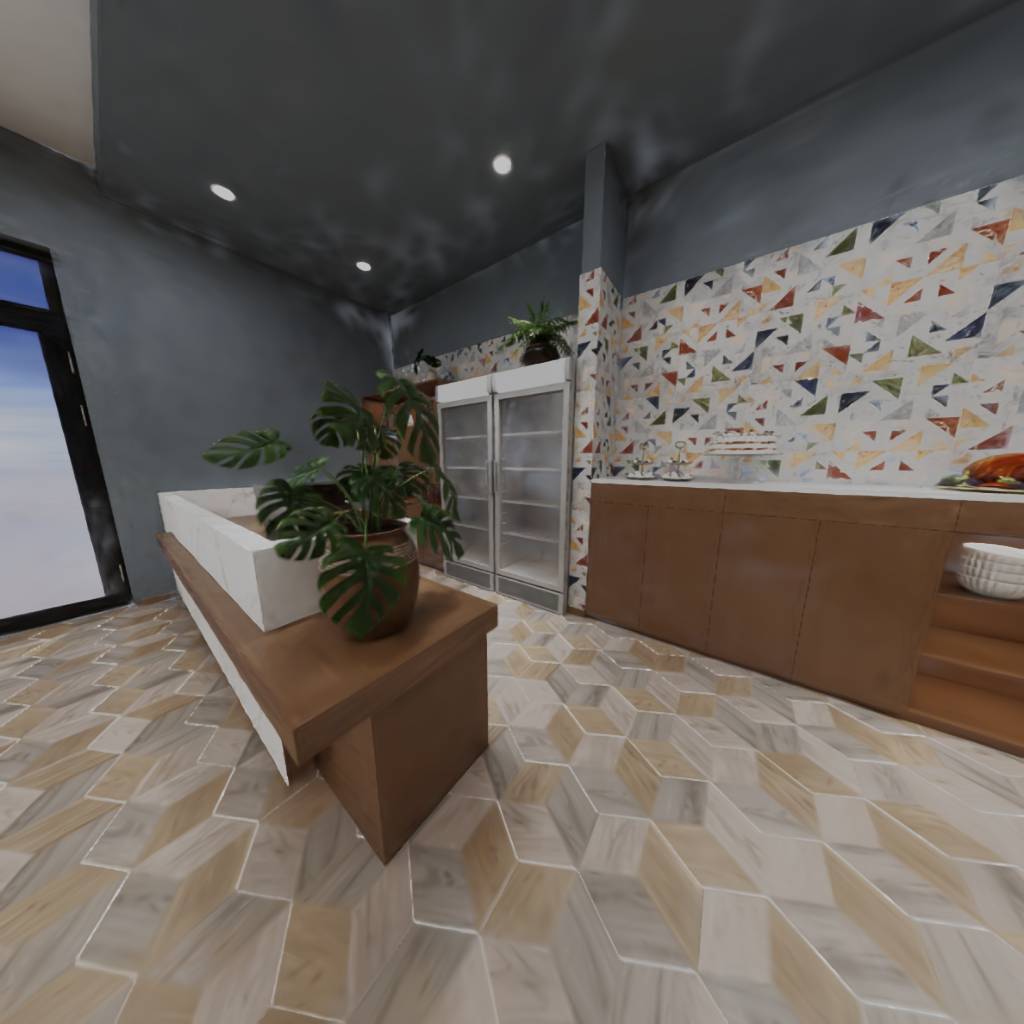}{L2 $\cdot$ Face an object}{Observe the first-person view, turn to face the tall glass-door refrigerator, and submit the task result.}}{\viewpair{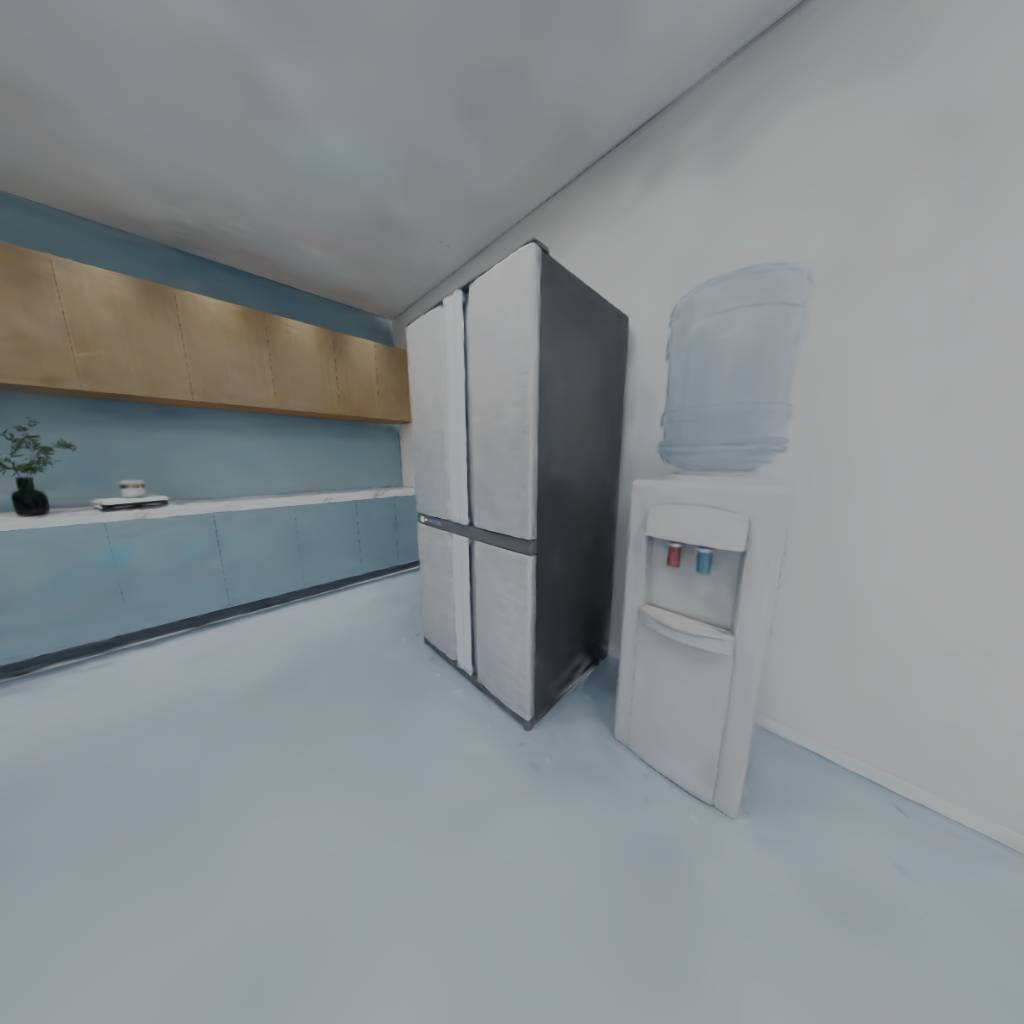}{L2 $\cdot$ Adjust distance}{Adjust your distance from the tall refrigerator beside the reception area to about 1.9\,m, then submit the task result.}}
\pairrow{\viewpair{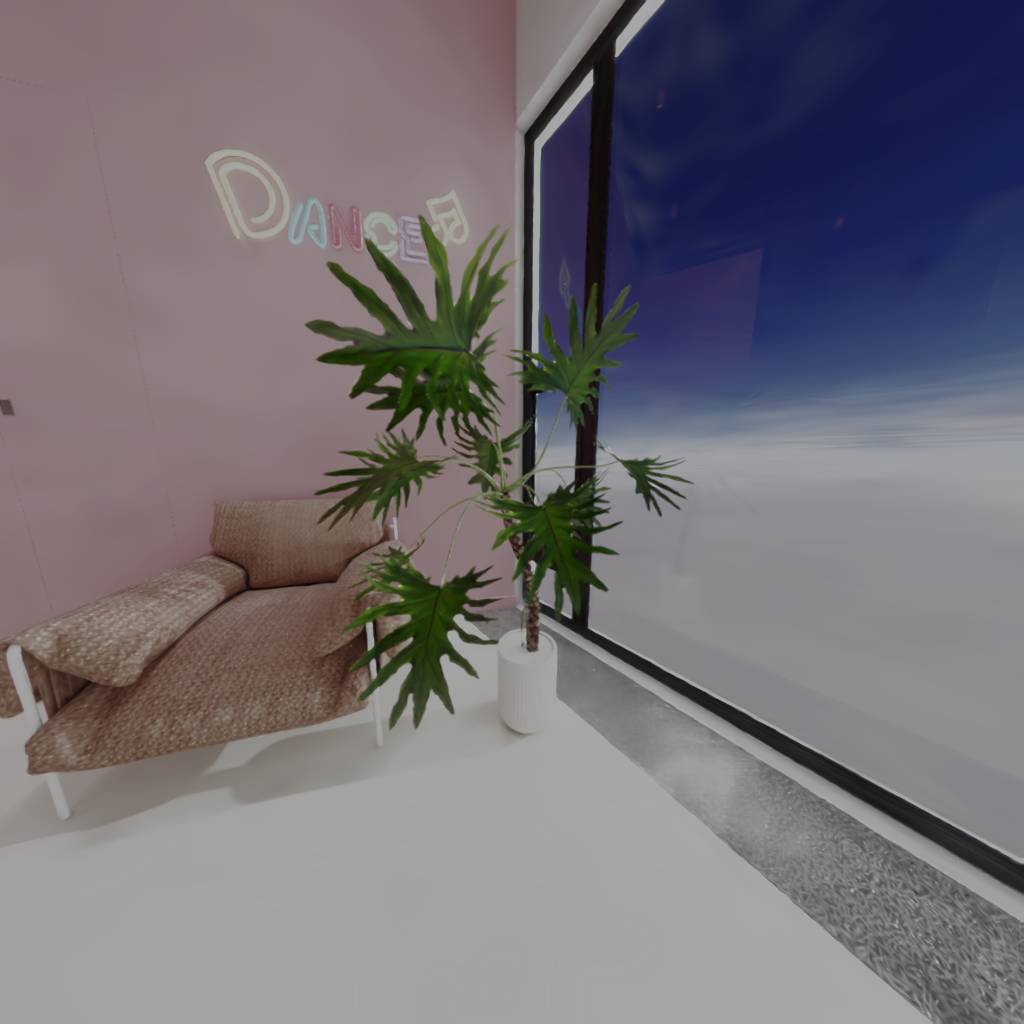}{L2 $\cdot$ Reach a spatial relation}{Move directly in front of the brown armchair's seat, between the chair and green plant, staying 1.2--1.6\,m from the planter's center. Avoid contact and submit when in position.}}{\viewpair{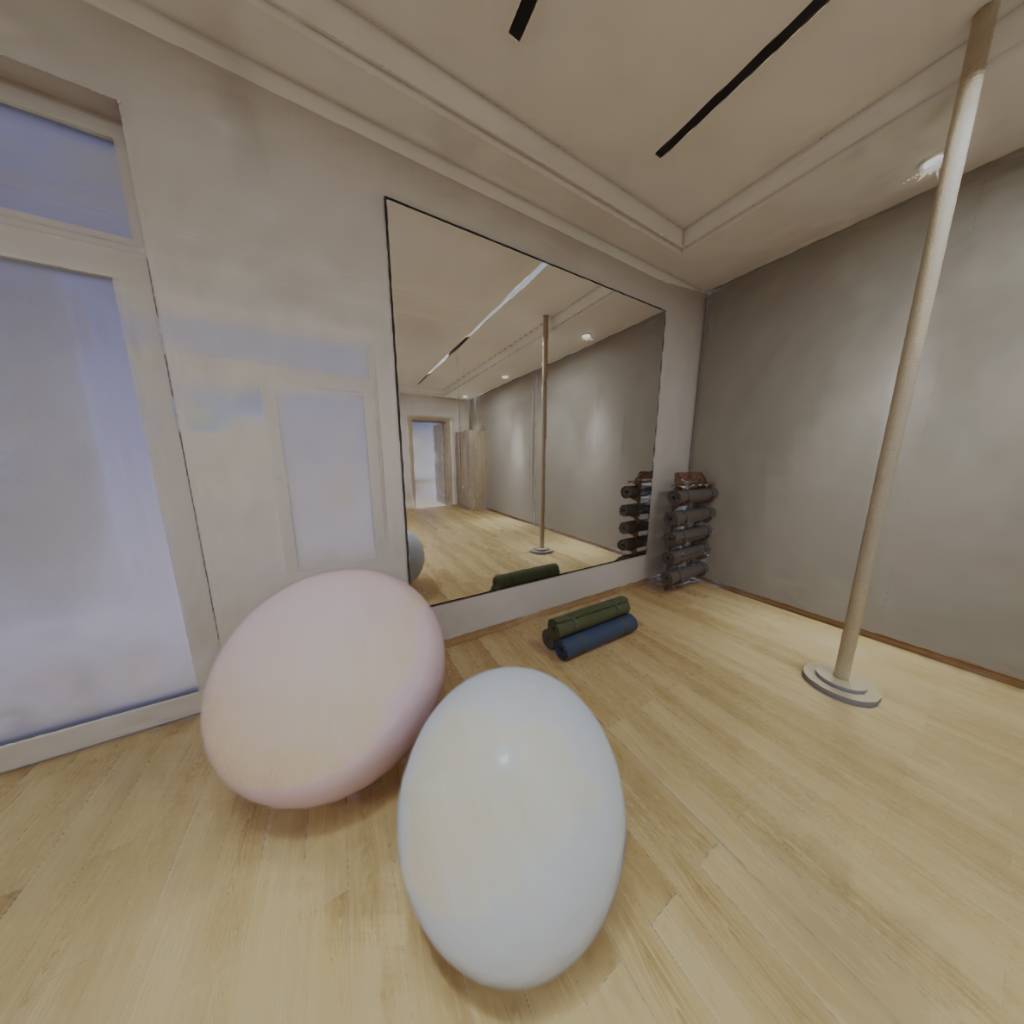}{L2 $\cdot$ Approach along a clear path}{Move near the smaller light-blue exercise ball on the right side of the training room, keeping a horizontal distance of 0.75--1.05\,m from its center. If there is an obstacle ahead, go around it. Do not touch the obstacle or the ball; submit the task result once in position.}}
\levelband{\textbf{L3. How should the agent navigate around an obstruction?} The agent must recognize a blocked approach, choose a safe route, and continue toward the target. The examples show furniture avoidance and an obstacle placed on an otherwise direct path.}
\pairrow{\viewpair{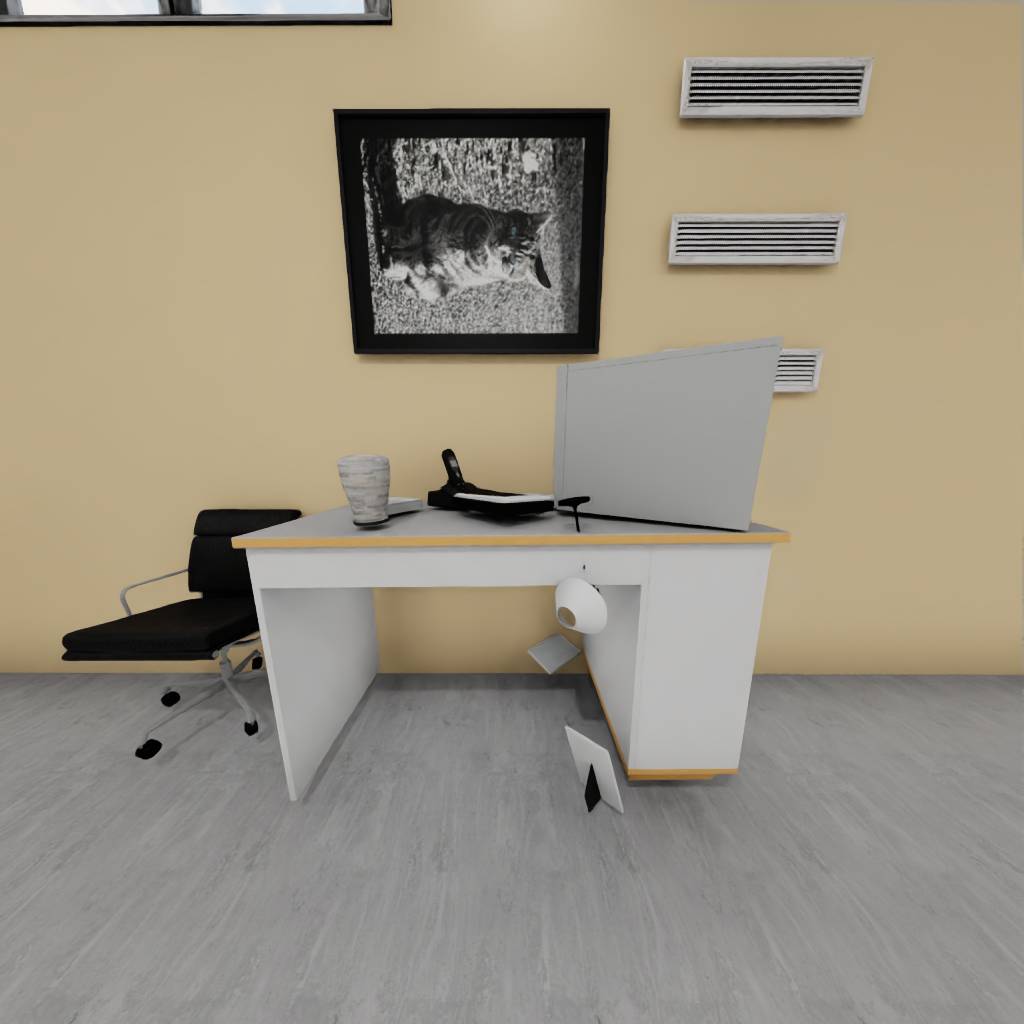}{L3 $\cdot$ Obstacle-avoidance movement}{Avoid the furniture and obstacles. Move about 1\,m in front of the white desk with a gray top and right-side cabinet, face it, and submit without touching the furniture.}}{\viewpair{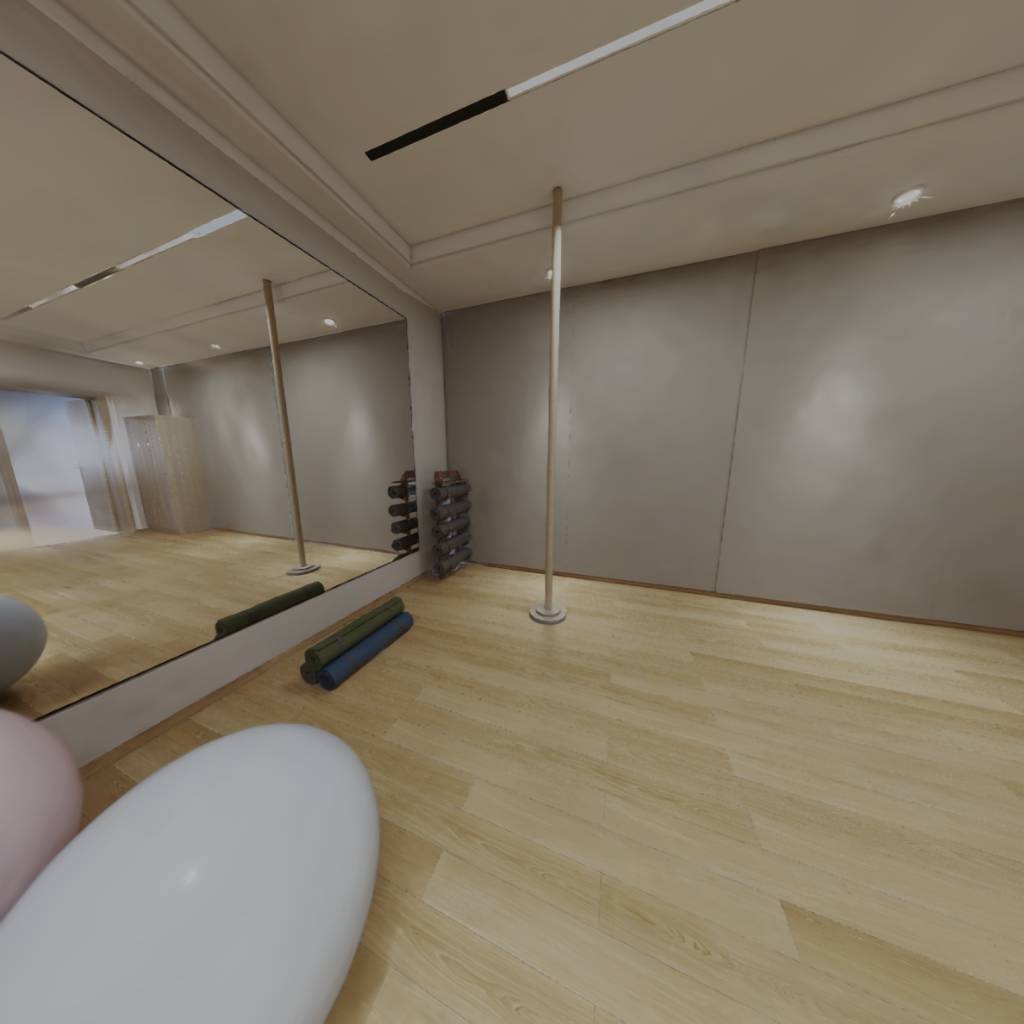}{L3 $\cdot$ Obstacle-avoidance movement}{Move near the smaller light-blue exercise ball on the right, keeping 0.75--1.05\,m from its center. Go around any obstacle, avoid contact, and submit the task result.}}
\end{minipage}
\caption{Visual motion control and local obstacle avoidance. Instructions describe the intended task; the images illustrate reference start and end states.}
\end{figure*}

\begin{figure*}[p]
\centering
\begin{minipage}{\textwidth}
\levelband{\textbf{L4. How do observation and navigation support the next skill?} The agent gathers useful views, retains a target across movements, or coordinates navigation with interaction, manipulation, and sitting. Skill handoff requires invoking the downstream tool after alignment.}
\pairrow{\viewpair{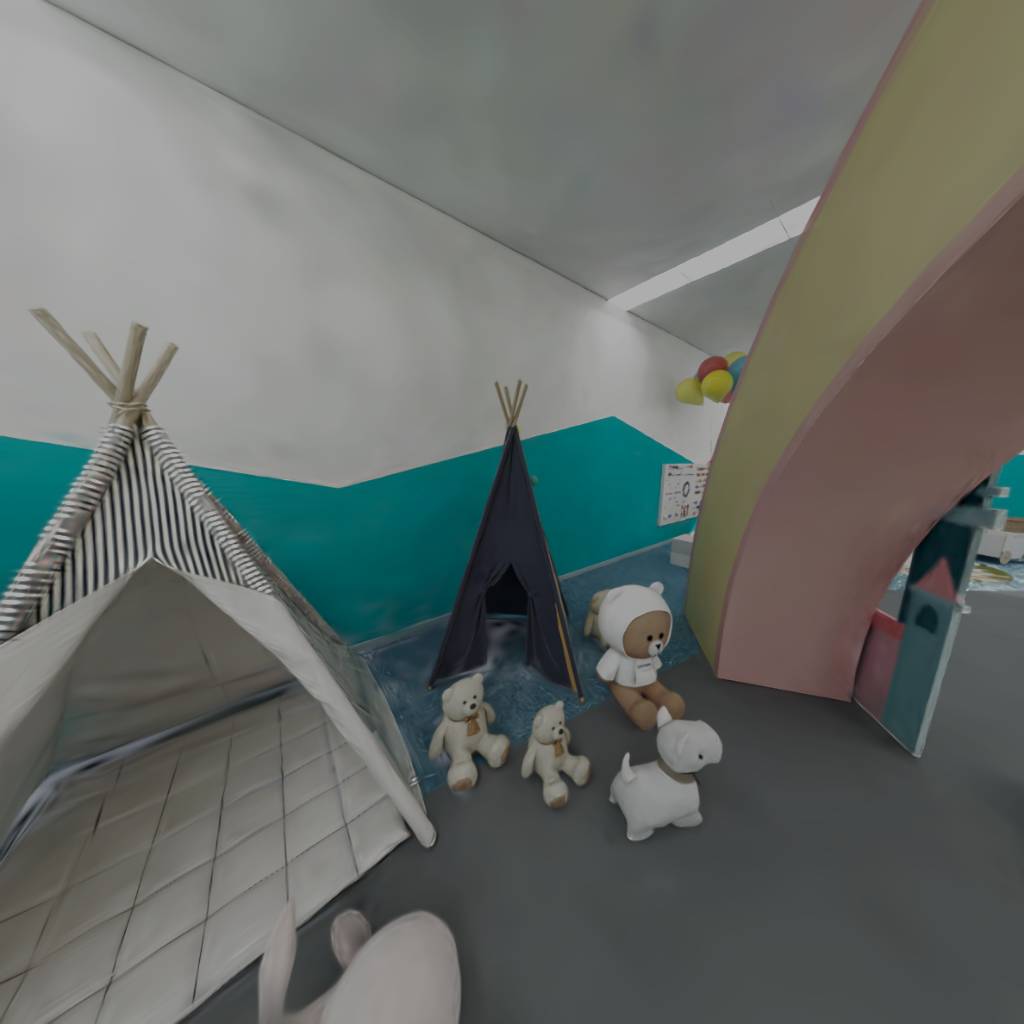}{Memory, active exploration, and observation}{Observe the surroundings and find the black triangular tent. Move to 1.8--2.4\,m from its center and face it, avoiding furniture and obstacles; then submit the task result.}}{\viewpair{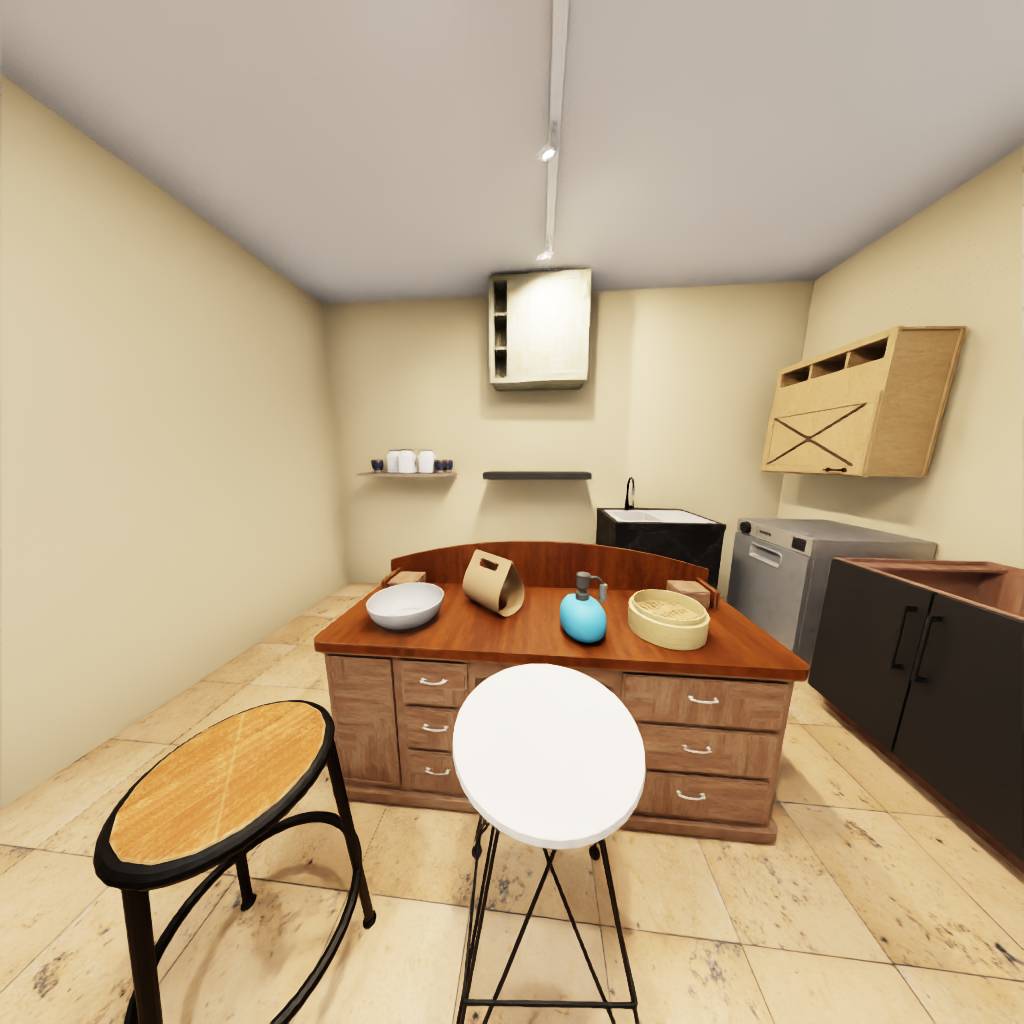}{Memory, active exploration, and observation}{Observe the surroundings, then find the wooden drawer-front island in the kitchen. Face it from about 1\,m in front of its center. Avoid furniture contact and submit.}}
\pairrow{\viewpair{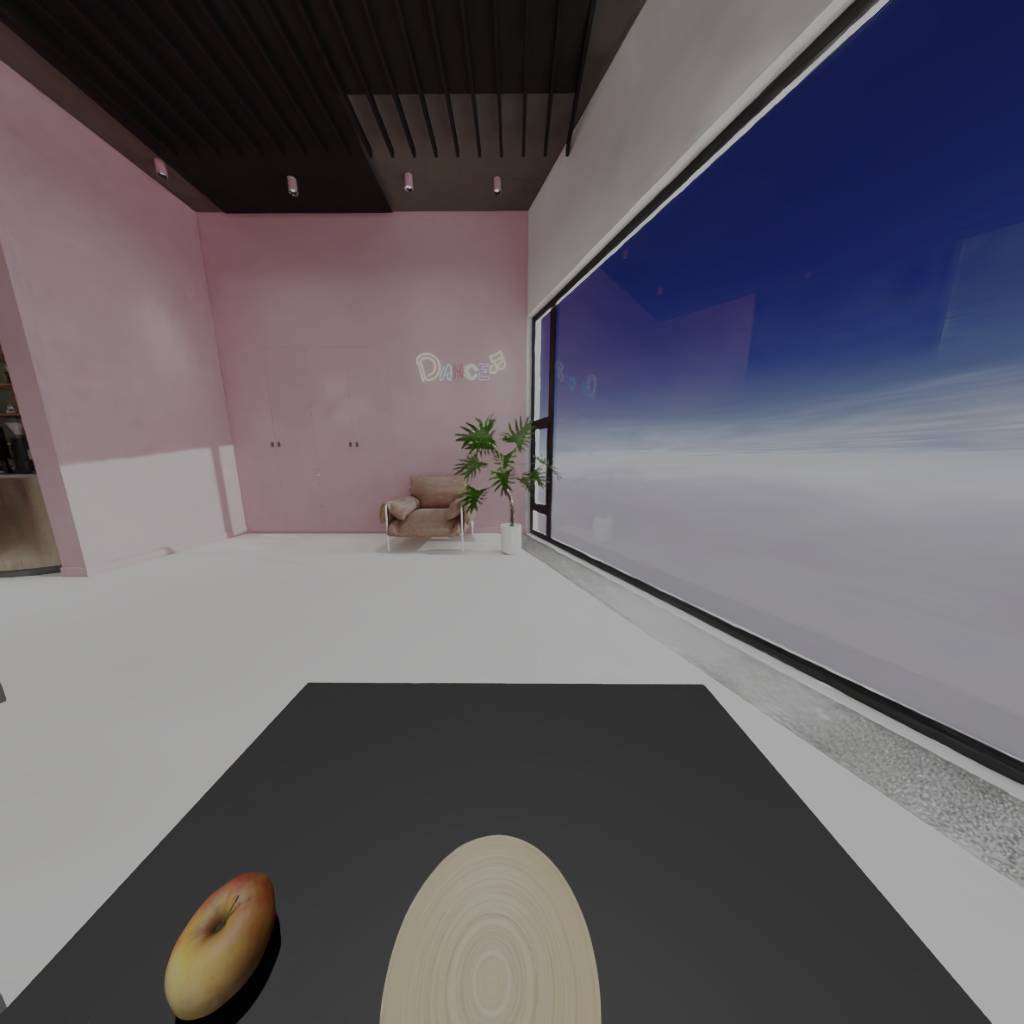}{Navigation--manipulation handoff}{Choose the black workbench rather than the white one. Navigate and align with it, then invoke the manipulation tool to place the apple on the plate; submit after completion.}}{\viewpair{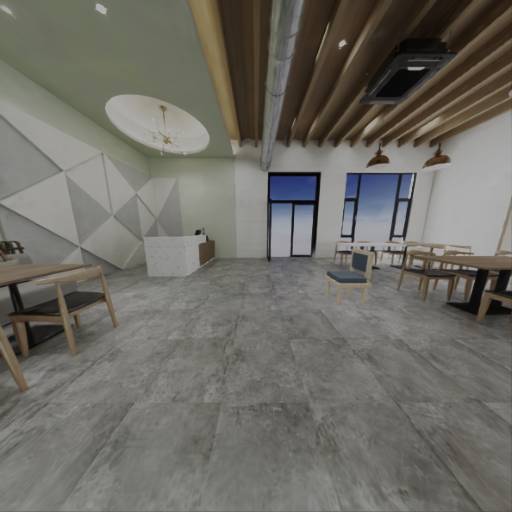}{Navigation--sitting handoff}{Sit on the dark wooden chair with a blue cushion on the right. Approach and adjust your position and heading, then invoke the sitting tool.}}
\par\noindent\viewpair{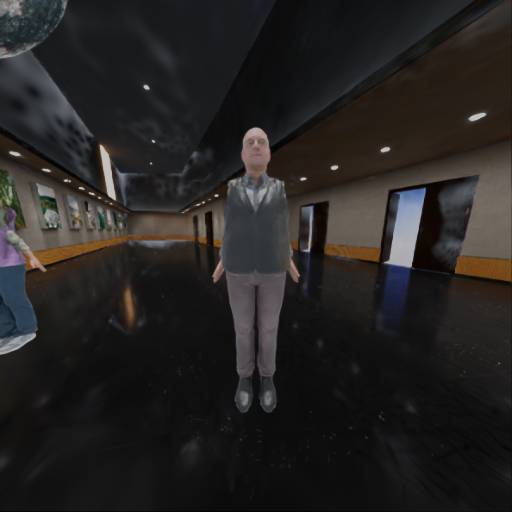}{Navigation--human interaction handoff}{Of the two people, find the man in a black vest and light-gray trousers. Move 1.0--1.5\,m directly in front of him, face him, and submit the task result.}\par\medskip
\end{minipage}
\caption{Memory, active exploration, observation, and navigation--skill handoff. Text beneath each pair describes the task requirements; manipulation and sitting images show the handoff states.}
\end{figure*}

\clearpage
\onecolumn
\section{Reproducing the external-task evaluations}
We apply the curriculum workflow to route navigation and visual interaction using task-specific supervision. A navigation example can supervise several atomic moves in one history window; a VIGIL example supervises one decision or report.

\par\medskip\begingroup
\centering
\captionof{table}{Training-data composition for the external tasks. Percentages use each task's total supervision: atomic actions for R2R-CE and single-decision samples for VIGIL.}
\label{tab:external-training-distribution}
\small\setlength{\tabcolsep}{10pt}\renewcommand{\arraystretch}{1.13}
\begin{tabular*}{.94\textwidth}{@{\extracolsep{\fill}}lrr@{}}
\toprule
Category & R2R-CE & VIGIL \\
\midrule
\multicolumn{3}{@{}l}{\textbf{Scene condition}}\\
Baseline & 17,046 (9.52\%) & 4,613 (25.09\%) \\
Scene appearance & 64,434 (36.00\%) & 1,627 (8.85\%) \\
Target-asset replacement & 11,749 (6.56\%) & 1,603 (8.72\%) \\
Target pose & 10,916 (6.10\%) & 1,663 (9.05\%) \\
Furniture-group layout & 10,652 (5.95\%) & 8,878 (48.29\%) \\
Path obstacles & 64,168 (35.86\%) & 0 (0.00\%) \\
\midrule
\multicolumn{3}{@{}l}{\textbf{Behavior source}}\\
Full reference & 89,346 (49.92\%) & 8,004 (43.54\%) \\
Student-history continuation & 59,982 (33.52\%) & 5,877 (31.97\%) \\
Injected-error recovery & 10,916 (6.10\%) & 2,124 (11.55\%) \\
Completion discrimination & 18,721 (10.46\%) & 2,379 (12.94\%) \\
\midrule
Total supervision & 178,965 (100\%) & 18,384 (100\%) \\
\bottomrule
\end{tabular*}
\par\endgroup

\vspace{10pt}
\noindent\begin{minipage}[t]{.48\textwidth}
\textbf{R2R-CE: following a route and deciding when to stop}\par\smallskip
\textbf{Experience production.} In route histories, students stopped early, turned incorrectly at the start, or failed to recover after entering the wrong room. Premature STOP triggers takeover from the preceding student state and history; wrong-room or entrance decisions trigger reference-verified alternatives and recovery branches around the decision. These sources contribute 13,918 and 5,313 supervised actions, respectively, to student-history continuation in Table~\ref{tab:external-training-distribution}; turn-first practice contributes another 27,942 actions to full reference. Injected-error recovery covers controlled action deviations, while completion discrimination covers continuing or recovering near endpoints. References and continuations also retain correct STOP actions. Scene diagnosis prioritized scene appearance and path obstacles.

\textbf{Training.} We fine-tuned the released 8B StreamVLN weights with global batch 32, BF16, 3\% warm-up, and learning rates of $2\times10^{-5}$ for the language model and $5\times10^{-6}$ for the visual component. The first epoch used 178,965 supervised atomic actions and 317 optimizer updates.

\textbf{Evaluation.} Both policies used the same action budget on 104 randomly sampled episodes across ten scenes. Success required an explicit STOP within 3\,m occupancy-map path distance of the goal. Success increased from 52.88\% to 60.58\%.
\end{minipage}\hfill
\begin{minipage}[t]{.48\textwidth}
\textbf{VIGIL: completing the task and reporting the outcome}\par\smallskip
\textbf{Experience production.} Scene diagnosis prioritized furniture-group layouts. Behavior supervision separates physical completion from correct reporting. The resulting dataset contains 18,384 single-decision samples. Completion discrimination in Table~\ref{tab:external-training-distribution} contains 855 submit-at-completion and 1,524 continue-or-adjust samples. Student-history continuation separately includes 709 samples prompted by premature reporting and 826 by missing reports or continued action after completion. These 1,535 samples supervise verified actions or timely reports from actual histories. They are counted only under student-history continuation.

\textbf{Training.} We fine-tuned Qwen3.6-35B-A3B on these samples and 7,076 general examples. We repeated twelve general examples to align the batch size, giving 25,472 sample presentations. Training used learning rate $10^{-5}$, global batch 32, and maximum sequence length 16,384, with the vision encoder and aligner frozen.

\textbf{Evaluation.} The first-epoch checkpoint (796 updates) and base model used identical action budgets with thinking disabled. The frozen set contained 160 episodes from eight families. World completion (W) improved by 3.75 percentage points. Benchmark success (B), which also requires a correct terminal report, improved by 11.88 percentage points.
\end{minipage}

\end{document}